%% file: main.tex
\documentclass[10pt,twocolumn,letterpaper]{article}

\usepackage{cvpr}              
\input{preamble}
\definecolor{cvprblue}{rgb}{0.21,0.49,0.74}
\usepackage[pagebackref,breaklinks,colorlinks,allcolors=cvprblue]{hyperref}
\usepackage{soul}
\usepackage{booktabs}
\usepackage{multirow}
\usepackage[table]{xcolor}

\def\confName{CVPR}
\def\confYear{2027}

\title{AnomCraft: A Data Pipeline and Benchmark for Mask-Free Reference-Guided Anomaly Generation}

\author{
Yuanzhi Wang\textsuperscript{1,2},
Ruiqi Li\textsuperscript{1,2},
Shangquan Sun\textsuperscript{1,2},
Xu He\textsuperscript{1,2},
Tianwei Zhang\textsuperscript{1,2},\\
MingXuan Weng\textsuperscript{2,3},
Shijian Lu\textsuperscript{1,2}\\[6pt]
\textsuperscript{1}\,Nanyang Technological University\\
\textsuperscript{2}\,Hyundai-NTU-A*STAR Corporate Lab\\
\textsuperscript{3}\,Hyundai Motor Group Innovation Center Singapore
}

\begin{document}
\maketitle
\input{sec/0_abstract}    
\input{sec/1_intro}
\input{sec/2_related_work}
\input{sec/3_method}
\input{sec/4_experiments}
\input{sec/5_conclusion}
\input{sec/6_LLM}
{
    \small
    \bibliographystyle{ieeenat_fullname}
    \bibliography{main}
}

\input{sec/X_suppl}

\end{document}

%% file: sec/0_abstract.tex
\begin{abstract}
Industrial anomaly generation aims to alleviate the scarcity of defective training samples in visual inspection.
However, existing methods often rely on defect-specific learning, textual conditioning, or predefined target masks, limiting their ability to accommodate new types of defects and support rich spatial variations.
In this paper, we introduce \textbf{AnomCraft}, a unified data pipeline and benchmark for mask-free reference-guided anomaly generation.
Given a normal image, an anomaly reference, and a coarse localization instruction, this paradigm enables faithful anomaly transfer and flexible spatial control without predefined target masks.
Rather than designing a specialized generative architecture, AnomCraft constructs reference-conditioned training data that empower pretrained image editing models with generalization capabilities in transferable anomaly generation.
We further establish a comprehensive benchmark for AnomCraft evaluations in spatial alignment, reference consistency, background preservation, and downstream utility.
Experiments across multiple pretrained backbones and model scales demonstrate consistent improvements in generation quality and downstream performance.
AnomCraft offers a model-agnostic foundation for studying anomaly generation beyond predefined masks, shifting the emphasis from explicit spatial specification to data-driven learning of transferable reference-guided synthesis capabilities.
\textbf{Code and data are available at:} \url{https://github.com/mdswyz/AnomCraft}
\end{abstract}

%% file: sec/1_intro.tex
\section{Introduction}
\label{sec:intro}
Industrial anomaly generation has emerged as a promising solution to the scarcity of defective samples in visual inspection, providing synthetic training data for anomaly detection and localization.
Despite recent advances in generative modeling, synthesizing realistic and diverse anomalies remains challenging.
An effective generator should faithfully reproduce the distinctive appearance of real defects while allowing variations in their locations, shapes, and scales, without compromising the underlying normal content.
However, existing works remain limited in their ability to accommodate new defects, specify fine-grained visual characteristics, and support flexible geometric variations.

\begin{figure}[t]
\centering{\includegraphics[width=\linewidth]{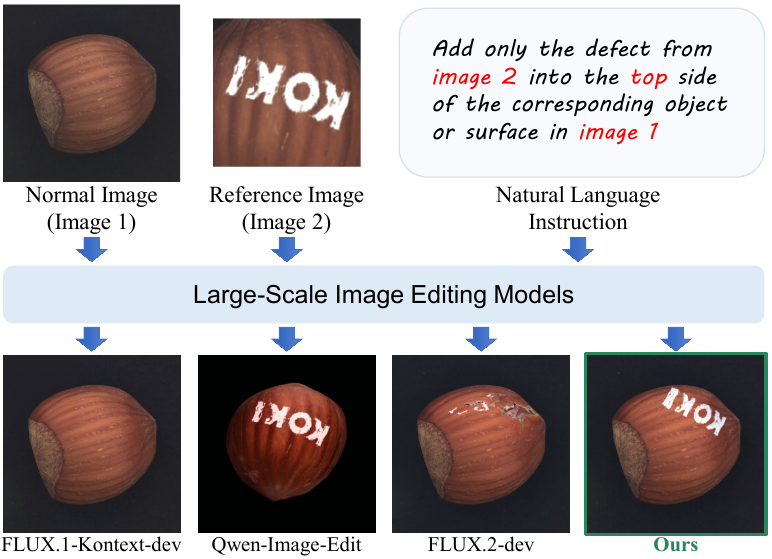}}
    \vspace{-0.7cm}
    \caption{Limitations of existing image editing models. FLUX.1-Kontext-dev fails to transfer the reference anomaly; Qwen-Image-Edit loses the target normal content; and FLUX.2-dev follows the spatial instruction but generates a reference-inconsistent anomaly. In contrast, AnomCraft-adapted FLUX.2-dev (Ours) faithfully transfers the anomaly while preserving normal content.
    }
    \label{fig:2}
    \vspace{-0.5cm}
\end{figure}

\begin{figure*}[t]
\centering{\includegraphics[width=\linewidth]{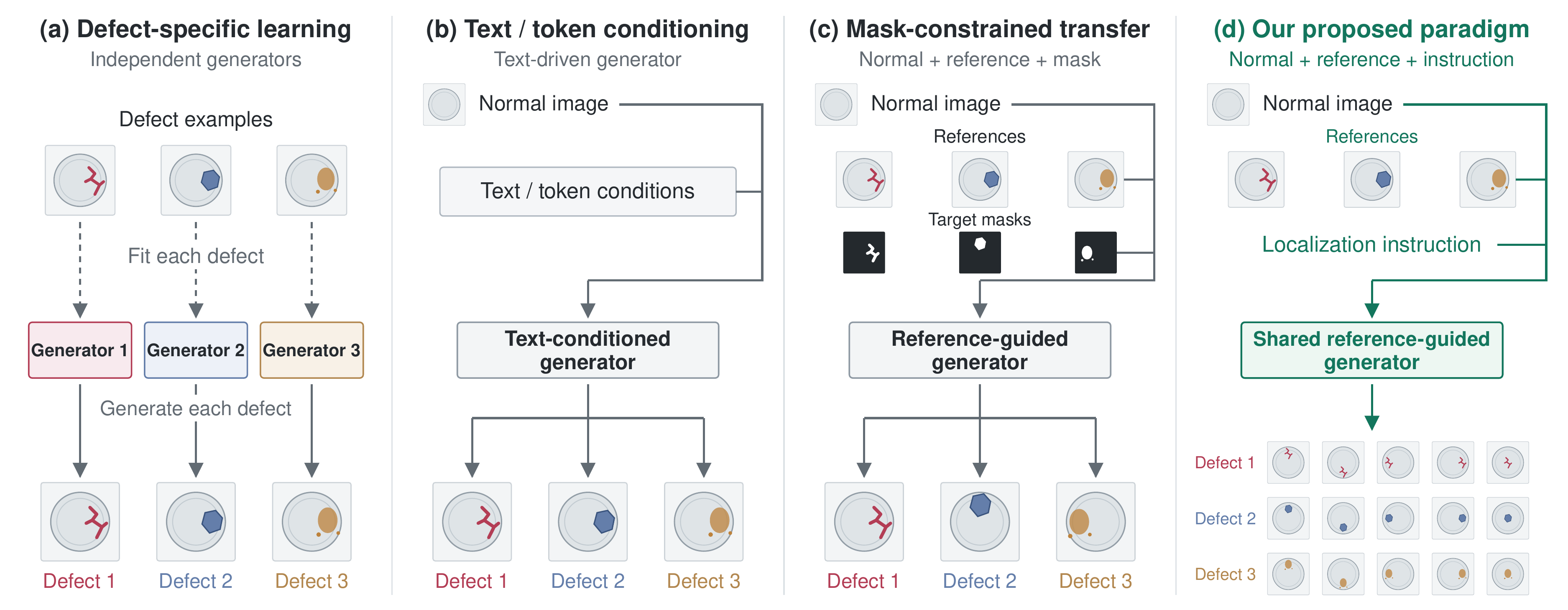}}
    \vspace{-0.8cm}
    \caption{Comparison of four paradigms for industrial anomaly generation. (a) Defect-specific learning relies on defect-specific generative parameters learned from individual defects, requiring additional learning to accommodate new defect types. (b) Text/token conditioning specifies anomaly concepts through textual descriptions or learned tokens, but struggles to convey fine-grained defect appearances. (c) Mask-constrained transfer incorporates visual references but relies on predefined target masks to constrain defect locations and spatial configurations. (d) Our proposed paradigm employs a shared reference-guided generator conditioned on a normal image, an anomaly reference, and a coarse localization instruction, enabling defect synthesis with diverse spatial variations without predefined defect masks.
    }
    \label{fig:1}
    \vspace{-0.67cm}
\end{figure*}

Most existing works can be broadly categorized under three representative paradigms as illustrated in Fig.~\ref{fig:1}, each exhibiting distinct limitations.
The first paradigm relies on defect-specific learning, as illustrated in Fig.~\ref{fig:1}(a), where dedicated generators or anomaly representations are learned from defect examples, as investigated in DFMGAN~\cite{DFMGAN}, AnomalyDiffusion~\cite{AnomalyDiffusion}, and DualAnoDiff~\cite{DualAnoDiff}.
While effective at capturing characteristic defect appearances, these methods bind generation capabilities to previously learned defect concepts.
Introducing new defects often requires additional optimization or dedicated parameter management.

The second paradigm employs text or learned tokens to condition anomaly generation, as illustrated in Fig.~\ref{fig:1}(b) and exemplified by AnomalyAny~\cite{AnomalyAny}, SeaS~\cite{SeaS}, and DeltaDeno~\cite{DeltaDeno}.
Textual descriptions provide intuitive semantic control, while learned tokens can encode defect-specific concepts within a generative framework.
Nevertheless, semantic descriptions such as ``scratch'' or ``crack'' often fail to capture the fine-grained textures, irregular boundaries, and distinctive structures of real defect instances.
Although tokens can encode visual characteristics, acquiring such representations still requires prior concept learning. Consequently, faithfully specifying arbitrary defect appearances through textual conditioning remains challenging.

The third paradigm introduces visual references for anomaly transfer, as illustrated in Fig.~\ref{fig:1}(c) and demonstrated by TF-IDG~\cite{TF-IDG}, O2MAG~\cite{O2MAG}, and UniDG~\cite{UniDG}.
By conditioning generation on real defect examples, these approaches provide more explicit appearance guidance than textual descriptions.
However, they commonly rely on predefined target masks to specify where anomalies should appear.
Although masks enable precise spatial control, they also constrain the defect regions and, particularly when tightly specified, their shapes and scales.
Generating different spatial configurations therefore requires modifying or resampling masks, making geometric diversity dependent on externally specified spatial constraints.

These limitations motivate our proposed paradigm: mask-free reference-guided anomaly generation, as illustrated in Fig.~\ref{fig:1}(d).
Rather than associating defect appearances with dedicated learned concepts or prescribing their geometries through target masks, this paradigm disentangles three complementary conditions: a normal image provides the underlying object and background, an anomaly reference specifies the desired visual appearance, and an optional coarse localization instruction indicates the intended spatial location.
Without predefined target masks, the generator determines the defect placement, shape, and extent according to the reference characteristics and target surface.
This formulation enables diverse spatial configurations of the same reference, enabling flexible variations in defect placement, shape, and scale while retaining appearance guidance and coarse localization control.

Although existing large-scale image editing models support the visual inputs and natural language instructions required by our proposed paradigm, such input compatibility does not necessarily translate into effective anomaly transfer.
As illustrated in Fig.~\ref{fig:2}, representative editing models exhibit distinct failure modes.
FLUX.1-Kontext-dev~\cite{Flux.1_kontext} largely preserves the normal image but fails to transfer the referenced anomaly.
Qwen-Image-Edit~\cite{Qwen-image} instead generates a reference-dominated output, losing the target normal content.
FLUX.2-dev~\cite{FLUX.2} successfully modifies the target image and follows the spatial instruction, yet produces hallucinated defect patterns that deviate from the reference appearance.
These observations reveal a fundamental gap between general-purpose image editing and mask-free reference-guided anomaly generation.
This gap reflects a mismatch in generation objectives: general-purpose editing typically favors visually coherent and plausible outputs, whereas anomaly generation requires deliberately introducing defects into otherwise normal images.
Bridging this gap requires \textit{jointly achieving reference-faithful anomaly transfer, normal content preservation, and spatial controllability without relying on predefined target masks.}

To realize our proposed paradigm, we introduce AnomCraft, a unified data pipeline and benchmark for mask-free reference-guided anomaly generation.
Rather than introducing a specialized generative architecture, AnomCraft enables existing pretrained large-scale image editing models to acquire reference-guided anomaly generation capabilities through carefully constructed training data.
Specifically, we develop a four-stage data construction pipeline that reconstructs spatially aligned normal and anomaly pairs, diversifies target backgrounds, introduces coarse spatial location annotations, and augments defect placements.
The resulting dataset comprises 2,955 training quadruples across 15 product categories and 60 product-defect combinations, providing structured supervision for transferring anomaly appearances while preserving normal content and supporting flexible spatial control.
Furthermore, we establish AnomCraft Benchmark with 1,480 standardized generation tasks to systematically evaluate mask-free reference-guided anomaly generation.
The benchmark assesses three complementary aspects of generation quality, including spatial alignment, reference consistency, and background preservation, alongside the utility of synthesized anomalies for anomaly detection and localization in downstream tasks.
Our main contributions are summarized as follows:
\begin{itemize}
    \item We introduce mask-free reference-guided anomaly generation as a flexible paradigm that enables faithful anomaly appearance transfer and coarse spatial control without requiring predefined target masks.
    \item We develop AnomCraft Pipeline, a four-stage data construction framework that produces 2,955 training quadruples, enabling existing pretrained image editing models to learn transferable anomaly generation capabilities.
    \item We establish AnomCraft Benchmark, comprising 1,480 standardized generation tasks with comprehensive evaluations of generation quality and downstream utility.
    \item Extensive experiments across five pretrained image editing backbones demonstrate consistent improvements in generation quality and downstream anomaly detection and localization. Evaluations on VisA show that detectors trained with MVTec AD synthetic data retain these gains on a different dataset without target-domain training.
\end{itemize}

%% file: sec/2_related_work.tex
\section{Related Work}

\textbf{Industrial Anomaly Generation.}
Industrial anomaly generation aims to alleviate the scarcity of defective samples by synthesizing realistic and diverse anomalies.
Early approaches, such as CutPaste~\cite{CutPaste} and DRAEM~\cite{DRAEM}, employ handcrafted patch manipulation or texture blending to construct synthetic anomalies.
GAN-based methods, including Defect-GAN~\cite{Defect-GAN} and DFMGAN~\cite{DFMGAN}, learn defect distributions through adversarial training.
More recently, diffusion-based approaches have substantially improved generation quality~\cite{AnomalyDiffusion,DualAnoDiff,AnomalyAny,DefectFill,CHIMERA,Anomagic,APO}.
AnomalyDiffusion~\cite{AnomalyDiffusion} learns anomaly representations through textual inversion, while DualAnoDiff~\cite{DualAnoDiff} jointly models global images and local anomalies.
Reference-guided methods, such as TF-IDG~\cite{TF-IDG} and O2MAG~\cite{O2MAG}, exploit real anomaly examples to guide defect synthesis, while UniDG~\cite{UniDG} explores unified defect generation.
REDiff-AD~\cite{REDiff-AD} synthesizes defects using automatically constructed planning masks.

\textbf{Instruction-Based Image Editing.}
Instruction-based image editing aims to modify input images according to user-provided conditions while preserving unrelated content.
InstructPix2Pix~\cite{InstructPix2Pix} establishes a framework for editing images through natural language instructions.
Subsequent works, including MagicBrush~\cite{MagicBrush} and AnyEdit~\cite{AnyEdit-Test}, highlight the importance of high-quality editing data for improving instruction-following capabilities.
Recent large-scale models, including FLUX.1-Kontext \cite{Flux.1_kontext}, Qwen-Image-Edit \cite{Qwen-image}, and FLUX.2 \cite{FLUX.2}, further advance image editing through flexible visual conditioning and natural language instructions.
Building on these advances, AnomCraft constructs task-specific training quadruples that combine normal images, anomaly references, and spatial instructions, enabling existing pretrained models to acquire mask-free reference-guided anomaly generation capabilities.

%% file: sec/3_method.tex
\section{AnomCraft}
\label{sec:method}

\begin{figure*}[t]
\centering{\includegraphics[width=\linewidth]{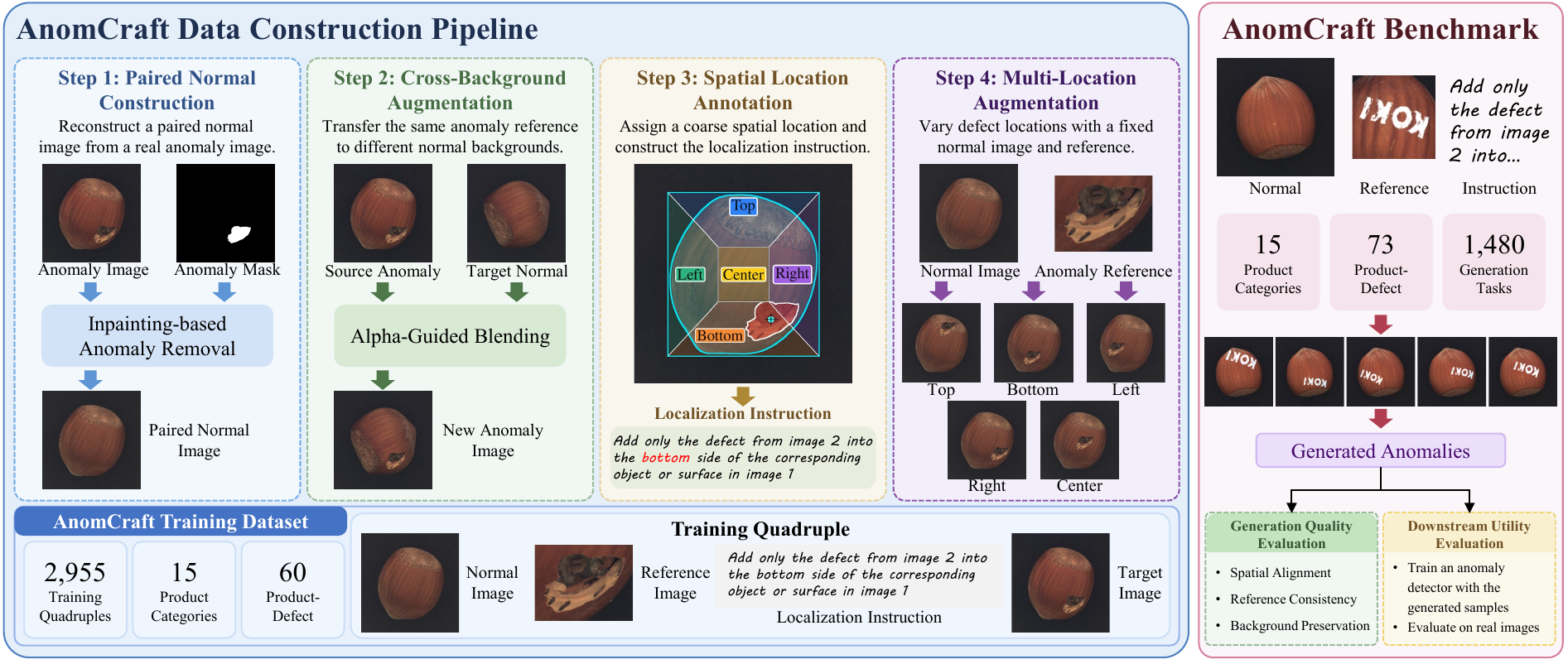}}
    \vspace{-0.78cm}
    \caption{Overview of AnomCraft. Left: The four-stage data construction pipeline produces 2,955 training quadruples through paired normal construction, cross-background augmentation, spatial location annotation, and multi-location augmentation. Right: AnomCraft Benchmark comprises 1,480 standardized generation tasks for evaluating generation quality and downstream utility.
    }
    \label{fig:framework}
    \vspace{-0.6cm}
\end{figure*}

As illustrated in Fig.~\ref{fig:framework}, AnomCraft comprises a data construction pipeline and a unified benchmark for mask-free reference-guided anomaly generation.
Given a normal image $I_n$, an anomaly reference $R_a$, and a textual instruction $P$, the generation task is formulated as
\begin{equation}
    \hat{I}_a = G_\theta(I_n,R_a,P;\epsilon),
\end{equation}
where $G_\theta$ denotes a generative model and $\epsilon$ represents generation stochasticity.
The normal image provides the content to be preserved, while the reference specifies the desired anomaly appearance.
The instruction indicates a coarse spatial location, leaving the precise defect placement, shape, and extent to the generator without requiring a predefined target mask.

To support this formulation, AnomCraft constructs training quadruples $\mathcal{Q}=(I_n,R_a,P,I_a)$, where $I_a$ is the target anomaly image used for supervision.
However, existing industrial anomaly datasets generally provide anomalous images and annotations without their spatially matched normal counterparts.
Moreover, learning reference-guided generation requires variations in normal backgrounds and defect locations to avoid overly restrictive correspondences.
We therefore develop a four-step data construction pipeline (Sec.~\ref{sec:pipeline}) and establish a unified benchmark to evaluate both generation quality and downstream utility (Sec.~\ref{sec:benchmark}).

\subsection{AnomCraft Pipeline and Dataset}
\label{sec:pipeline}
As shown in Fig.~\ref{fig:framework}, we construct AnomCraft based on the MVTec AD~\cite{MVTec} dataset, which comprises 15 industrial product categories with diverse real-world anomalies and pixel-level annotations.
Our pipeline consists of four steps: Paired Normal Construction, Cross-Background Augmentation, Spatial Location Annotation, and Multi-Location Augmentation.
Together, these steps organize real anomaly examples into reference-guided editing supervision.

\textbf{Paired Normal Construction:}
Industrial anomaly datasets typically lack normal images spatially aligned with their corresponding anomalous images.
Directly pairing an anomalous image with an arbitrary normal sample may introduce differences in object appearance, pose, and background, making it difficult to isolate the intended anomaly modification.
To address this, we reconstruct a paired normal image by removing the defect from a real anomaly image.
Specifically, given an anomaly image $I_a$ and its annotation mask $M$, we employ a pretrained inpainting model $F_{\text{inp}}$ to reconstruct the normal content:
\begin{equation}
    I_n=F_{\text{inp}}(I_a,M,P_{\text{remove}}),
\end{equation}
where $P_{\text{remove}}$ denotes the anomaly removal instruction.
We use FLUX.1-Fill-dev~\cite{flux2024} for this reconstruction and extract an anomaly reference $R_a$ by cropping the defect region with surrounding context.
The reconstructed normal image and original anomalous image form a spatially aligned editing pair, while the reference provides appearance guidance.
After quality screening, we obtain 606 initial training samples. Notably, anomaly masks are used only during offline data construction rather than as generation inputs.
More details are provided in the supplementary material (Sec.~\ref{app_Paired_Normal Construction}).

\textbf{Cross-Background Augmentation:}
Although the initial pairs establish spatial correspondence, the anomaly reference and target image originate from the same source, sharing both defect appearance and surrounding background.
Such correlations may encourage a generator to copy reference patches rather than transfer anomaly characteristics to different normal surfaces.
We therefore introduce cross-background augmentation to decouple reference appearance from target background.

Specifically, we transfer source anomalies onto different normal images from the same product category through alpha-guided blending.
To further enhance spatial diversity, the anomaly patch and its mask are jointly transformed through scaling and rotation.
We then dilate and Gaussian-blur the transformed mask to obtain a soft blending mask (alpha map) $A$, and construct a new anomaly target $I_a'$ as
\begin{gather}
    A=\operatorname{GaussianBlur}(\operatorname{Dilate}(M^\tau)),\\
    I_a'=A\odot I_a^\tau+(1-A)\odot I_n',
\end{gather}
where $I_a^\tau$ and $M^\tau$ denote the transformed anomaly image and mask, $I_n'$ is a new normal background, and $\odot$ represents element-wise multiplication.
The alpha map preserves the source anomaly appearance while enabling smooth transitions to the target surface, ensuring regions outside the blending area remain unchanged.
Further details are provided in the supplementary material (Sec.~\ref{app_Cross_Background_Augmentation}).

Importantly, the anomaly reference remains unchanged while the target background varies, producing new training pairs.
After quality screening, this step contributes 567 additional samples, encouraging the generator to transfer anomaly characteristics across different normal contexts.

\begin{figure}[t]
\centering{\includegraphics[width=\linewidth]{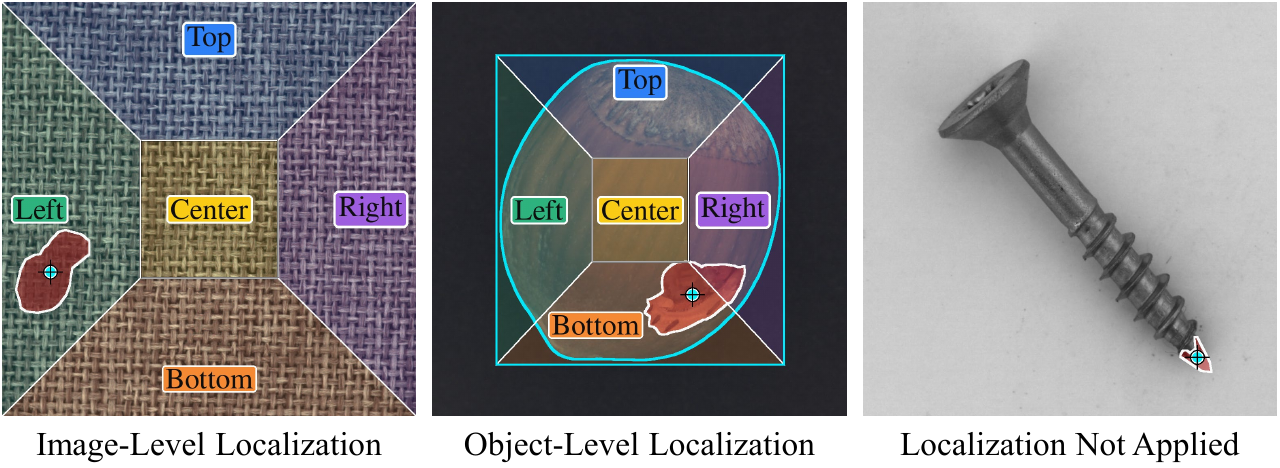}}
    \vspace{-0.67cm}
    \caption{Illustration of spatial location annotation. Five regions are defined over the full image or the object bounding box based on the object's spatial extent. Localization annotation is omitted for anomalies inherently associated with specific object structures.
    }
    \label{fig:step}
    \vspace{-0.5cm}
\end{figure}

\textbf{Spatial Location Annotation:}
To support coarse spatial instructions without predefined target masks, we require a consistent location representation across different product categories.
Directly using absolute image coordinates may conflate the object's position within the image with the anomaly's location relative to the object.
Inspired by the five-region spatial representation~\cite{location-cvpr,location-pami}, we adopt five mutually exclusive location labels: \textit{top, bottom, left, right, and center}.
As illustrated in Fig.~\ref{fig:step}, we adopt two coordinate frames according to the spatial extent of the target object.
For texture categories or objects occupying most of the image, we use an image-level coordinate frame, taking the entire image as the valid spatial range.
When the object is substantially smaller than the image, we adopt an object-level coordinate frame, using SAM 3~\cite{sam3} to segment the normal object and determine its bounding box.
For anomalies tied to specific object regions, localization annotation is omitted because their placement is determined by the object structure rather than arbitrary spatial instructions.

Let $B=(x_0,y_0,x_1,y_1)$ denote the valid coordinate frame, defined by either the image boundaries or the object bounding box.
Given the anomaly mask $M$, we first compute its area-weighted centroid using all foreground pixels:
\begin{equation}
    c_x\!=\!\frac{1}{|M|}\!\sum_{(x,y)\in M}\!(x+0.5),~~
c_y\!=\!\frac{1}{|M|}\!\sum_{(x,y)\in M}\!(y+0.5),
\end{equation}
where $|M|$ denotes the number of anomaly pixels.
We then normalize the centroid into the coordinate range $[-1,1]$:
\begin{equation}
    u=2\frac{c_x-x_0}{x_1-x_0}-1,
\qquad
v=2\frac{c_y-y_0}{y_1-y_0}-1,
\end{equation}
where the horizontal and vertical axes point rightward and downward, respectively.
To determine the spatial label, we divide each normalized axis into three equal intervals and define the intersection of the middle intervals as the central region.
The remaining space is assigned according to the dominant horizontal or vertical displacement.
Letting $C=\left(|u|\leq\frac13\right)
\land
\left(|v|\leq\frac13\right)$, the location label is defined as
\begin{equation}
\ell(u,v)=
\begin{cases}
\text{center}, & C,\\
\text{left}, & \neg C,\ |u|>|v|,\ u<0,\\
\text{right}, & \neg C,\ |u|>|v|,\ u>0,\\
\text{top}, & \neg C,\ |u|\leq|v|,\ v<0,\\
\text{bottom}, & \neg C,\ |u|\leq|v|,\ v>0.
\end{cases}
\end{equation}
This formulation yields five non-overlapping spatial regions, ensuring that each eligible anomaly receives a unique location label.
Based on the assigned label, we construct a corresponding natural language instruction to complete the training quadruple.
For structurally constrained anomalies or those with extensive spatial coverage, we retain location-free instructions rather than imposing potentially inappropriate spatial labels.
Additional implementation details are provided in the supplementary material (Sec.~\ref{app_Spatial_Location_Annotation}).

\textbf{Multi-Location Augmentation:}
Spatial annotation alone associates each anomaly with its observed location but does not establish how the same reference should be applied at different locations.
To explicitly strengthen location-conditioned generation, we introduce multi-location augmentation while keeping the normal image and anomaly reference fixed.
For each eligible sample, we independently construct anomaly targets at valid locations within the five predefined regions, using translation and the same alpha-guided blending strategy.
Each target is paired with its corresponding localization instruction, yielding $\left\{
(I_n, R_a, P_\ell, I_a^\ell)
\right\}_{\ell \in \mathcal{L}_{\text{valid}}}$, where $\mathcal{L}_{\text{valid}}\subseteq\{\text{top},\text{bottom},\text{left},\text{right},\text{center}\}$ denotes the valid location labels for each sample.
Candidate placements are constrained to the image boundaries and, when applicable, the object region.
After quality screening, it contributes 1,782 additional samples. By associating identical normal and reference inputs with different location-specific targets, the resulting data explicitly encourage sensitivity to spatial instructions without prescribing masks during generation.

\textbf{AnomCraft Dataset.}
The complete pipeline produces 2,955 training quadruples across 15 product categories and 60 product–defect combinations.
Among them, 2,815 samples contain coarse localization instructions, while 140 use location-free instructions.
The resulting dataset provides paired supervision with variations in both normal backgrounds and anomaly locations, supporting the learning of mask-free reference-guided anomaly generation.
Further dataset statistics, including candidate counts, retained samples, and retention rates across the construction stages, are provided in the supplementary material (Sec.~\ref{app_Data_Construction_Statistics}).

\begin{table*}[t]
  \centering
  \caption{
    Generation quality evaluation on the AnomCraft benchmark.
    Bold denotes the better result within each backbone pair.
  }
  \vspace{-0.3cm}
  \label{tab:generation_quality}
  \setlength{\tabcolsep}{10pt}
  \scalebox{0.91}{
  \begin{tabular}{lccccc}
    \toprule
    \multirow{2}{*}{Method}
      & Spatial Alignment
      & \multicolumn{2}{c}{Reference Consistency}
      & \multicolumn{2}{c}{Background Preservation} \\
    \cmidrule(lr){2-2}
    \cmidrule(lr){3-4}
    \cmidrule(lr){5-6}
      & Acc. (\%) $\uparrow$
      & DINO $\uparrow$
      & CLIP $\uparrow$
      & LPIPS $\downarrow$
      & PSNR (dB) $\uparrow$ \\
    \midrule

    FLUX.2-klein-4B~\cite{FLUX.2}
      & 38.93 & 0.5718 & 0.8006 & 0.2672 & 22.8842 \\
    \rowcolor{gray!10}
    FLUX.2-klein-4B + AnomCraft
      & \textbf{68.30} & \textbf{0.6966} & \textbf{0.8325}
      & \textbf{0.1760} & \textbf{31.2792} \\
    \addlinespace[3pt]

    FLUX.2-klein-9B~\cite{FLUX.2}
      & 52.50 & 0.6010 & 0.7956 & 0.2096 & 27.8271 \\
    \rowcolor{gray!10}
    FLUX.2-klein-9B + AnomCraft
      & \textbf{85.63} & \textbf{0.7217} & \textbf{0.8389}
      & \textbf{0.1606} & \textbf{33.0406} \\
    \addlinespace[3pt]

    FLUX.1-Kontext-dev~\cite{Flux.1_kontext}
      & 19.64 & 0.4805 & 0.7775 & 0.1939 & 27.3376 \\
    \rowcolor{gray!10}
    FLUX.1-Kontext-dev + AnomCraft
      & \textbf{85.27} & \textbf{0.7237} & \textbf{0.8438}
      & \textbf{0.1612} & \textbf{35.2051} \\
    \addlinespace[3pt]

    Qwen-Image-Edit~\cite{Qwen-image}
      & 42.23 & 0.4930 & 0.7377 & 0.2966 & 21.4068 \\
    \rowcolor{gray!10}
    Qwen-Image-Edit + AnomCraft
      & \textbf{91.43} & \textbf{0.7606} & \textbf{0.8634}
      & \textbf{0.1692} & \textbf{35.8094} \\
    \addlinespace[3pt]

    FLUX.2-dev~\cite{FLUX.2}
      & 62.41 & 0.5772 & 0.7867 & 0.2567 & 25.9390 \\
    \rowcolor{gray!10}
    FLUX.2-dev + AnomCraft
      & \textbf{90.98} & \textbf{0.7956} & \textbf{0.8763}
      & \textbf{0.1578} & \textbf{36.2186} \\
    \bottomrule
  \end{tabular}
  }
  \vspace{-0.5cm}
\end{table*}

\subsection{AnomCraft Benchmark}
\label{sec:benchmark}
Beyond constructing training data, we establish AnomCraft Benchmark to systematically evaluate mask-free reference-guided anomaly generation.
This task requires simultaneously transferring reference-specific anomaly appearances, following coarse spatial instructions, and preserving normal content.
Accordingly, our benchmark jointly evaluates \textbf{generation quality} and \textbf{downstream utility} using the same generated samples, as illustrated in Fig.~\ref{fig:framework}.

\textbf{Benchmark Construction.}
A practical generation benchmark should cover diverse products, anomaly appearances, and spatial conditions while maintaining a manageable evaluation budget for comparing multiple generative models.
Existing image editing benchmarks, such as GEdit-Bench~\cite{GEdit-Bench}, KontextBench~\cite{Flux.1_kontext}, and AnyEdit-Test~\cite{AnyEdit-Test}, adopt compact evaluation sets of 606, 1,026, and 1,250 tasks, respectively.
Motivated by these task-oriented evaluation practices, we construct a fixed benchmark.
Based on MVTec AD, the benchmark covers all 15 product categories and 73 product–defect combinations. 
We select two normal images per product and four anomaly references per product–defect combination.
For 28 combinations suitable for spatial localization, we enumerate five location instructions; the remaining 45 combinations are evaluated without location constraints. The resulting number of generation tasks is 1,480, comprising 1,120 location-conditioned and 360 location-free tasks, with 292 unique anomaly references.
Each evaluated model follows the same fixed task list and generation budget, ensuring consistent comparisons.
Notably, 157 anomaly references (53.8\%) are unseen in the training dataset, enabling the evaluation of models' generalization ability to new anomalies.

\begin{figure*}[t]
\centering{\includegraphics[width=0.92\linewidth]{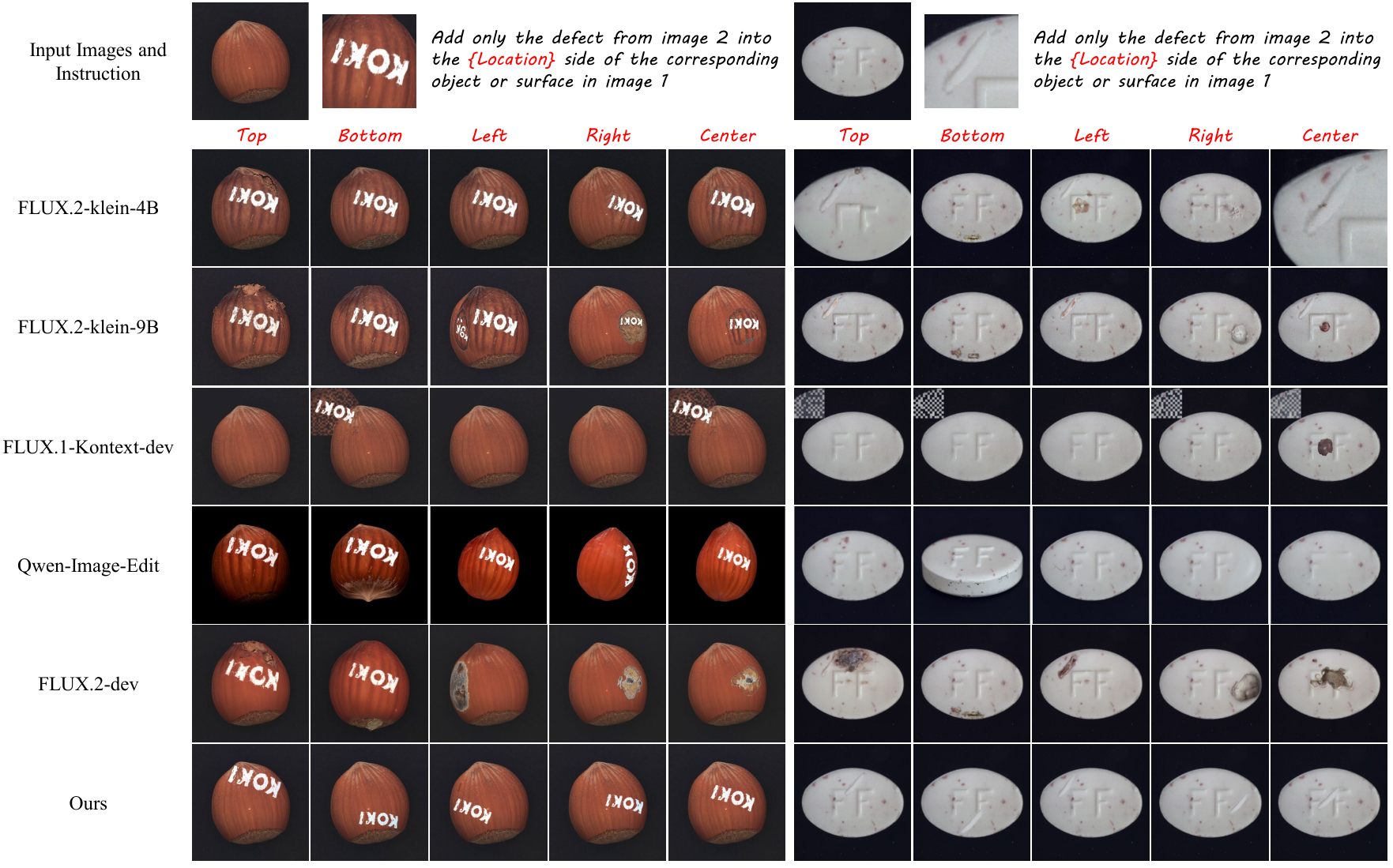}}
    \vspace{-0.2cm}
    \caption{Qualitative comparisons on Hazelnut and Pill under five spatial instructions. Ours denotes FLUX.2-dev + AnomCraft.
    }
    \label{fig:vis_1}
    \vspace{-0.47cm}
\end{figure*}

\textbf{Generation Quality Evaluation.}
Inspired by the multidimensional evaluation practices of existing image editing benchmarks \cite{PIE-Bench,Ice-bench}, we design a task-specific evaluation protocol covering three complementary aspects of generation quality: spatial alignment, reference consistency, and background preservation.
These dimensions capture the key goals of mask-free reference-guided anomaly generation.

\textit{Spatial Alignment.}
Without predefined target masks, the generator must determine the anomaly placement according to a coarse localization instruction.
Therefore, we evaluate whether the generated anomaly appears in the requested region.
Given a normal image and its generated output, we extract an anomaly pseudo-mask from their image differences.
We then apply the spatial classification scheme in Sec.~\ref{sec:pipeline} to determine the generated anomaly location $\hat\ell$, which is compared with the requested location $\ell$.
Accordingly, spatial alignment accuracy (Acc.) is computed over all location-conditioned tasks as
\begin{equation}
\text{Acc} =
\frac{100}{|\mathcal{T}_{\text{loc}}|}
\sum_{i \in \mathcal{T}_{\text{loc}}}
\mathbf{1}[\hat{\ell}_i = \ell_i],
\end{equation}
where $\mathcal{T}_{\text{loc}}$ denotes the 1,120 location-conditioned tasks.
Outputs with empty anomaly pseudo-masks are counted as incorrect rather than excluded.
Importantly, pseudo-mask extraction is independent of the requested location to avoid introducing evaluation bias. Further implementation details are provided in the supplementary material (Sec.~\ref{app_Anomaly_Pseudo_Mask_Extraction}).

\textit{Reference Consistency.}
As the reference specifies the desired anomaly appearance, we assess whether the generated defect preserves its visual characteristics.
Following ICE-Bench~\cite{Ice-bench}, we evaluate reference consistency using DINO~\cite{Dinov2} and CLIP~\cite{clip} cosine similarities. Specifically, we compare the generated anomaly region with the anomaly reference using DINOv2-giant and CLIP ViT-L/14-336. Outputs without detectable anomalies receive zero scores.

\textit{Background Preservation.}
Anomaly generation should preserve normal content outside the intended defect region.
Following prior works~\cite{PIE-Bench,Lime,ReAtCo}, we evaluate background preservation using LPIPS~\cite{lpips} and PSNR.
For correctly localized outputs or tasks without location instructions, we compute LPIPS and PSNR between the generated and normal images over regions outside the detected anomaly mask.
For incorrectly localized outputs or those with undetermined anomaly locations, we instead evaluate regions outside the instructed target region, thereby penalizing unintended modifications to the original normal content.

\textbf{Downstream Utility Evaluation.}
The ultimate purpose of industrial anomaly generation is not merely to produce visually realistic defects but to provide effective training data for anomaly detection and localization.
Previous anomaly generation studies have demonstrated the importance of evaluating synthesized anomalies through downstream detection performance.
Therefore, we further assess the utility of the same 1,480 generated samples used for generation quality evaluation, together with their automatically extracted anomaly pseudo-masks.

Following AnomalyAny \cite{AnomalyAny}, we adopt a CLIP-based anomaly detection network with trainable adapters, using the generated anomalies and their pseudo-masks for training.
We report image-level AUROC (I-AUC) and max-F1 scores (I-F1), together with pixel-level AUROC (P-AUC), max-F1 scores (P-F1), and Per-Region-Overlap (PRO).
Downstream evaluation is conducted on 1,725 real test images from MVTec AD. We repeat detector training with five random seeds and report the mean and standard deviation.
By evaluating generation quality and downstream utility on the same samples, this benchmark builds a consistent protocol for connecting reference-guided synthesis with its practical value for industrial inspection.

%% file: sec/4_experiments.tex
\section{Experiments}

\subsection{Experimental Settings}
We evaluate AnomCraft on five pretrained image editing backbones, including FLUX.2-klein-4B~\cite{FLUX.2}, FLUX.2-klein-9B~\cite{FLUX.2}, FLUX.1-Kontext-dev (12B)~\cite{Flux.1_kontext}, Qwen-Image-Edit (20B)~\cite{Qwen-image}, and FLUX.2-dev (32B)~\cite{FLUX.2}.
All backbones are adapted using the 2,955 training quadruples constructed by AnomCraft.
We employ LoRA with a rank of 32 and the AdamW optimizer with a learning rate of $1\times10^{-4}$.
Training is conducted on a single NVIDIA H200 GPU with a per-step batch size of 1 and gradient accumulation over 8 steps, yielding an effective batch size of 8.
For generation quality evaluation, we compare each pretrained backbone with its AnomCraft-adapted counterpart on the same 1,480 fixed generation tasks. For downstream evaluation, we use the generated samples and their pseudo-masks to train anomaly detectors, which are subsequently evaluated on real test images.
Detector training is repeated with five random seeds using fixed generated data, and results are reported as the mean and standard deviation.

\subsection{Generation Quality Evaluation}

\textbf{Quantitative Results.}
Tab.~\ref{tab:generation_quality} presents the generation quality results on AnomCraft Benchmark.
Across all five backbones, AnomCraft consistently improves spatial alignment, reference consistency, and background preservation, demonstrating its effectiveness across different model architectures and scales.
Notably, spatial alignment accuracy increases by 28.57 to 65.63 percentage points.
For example, FLUX.1-Kontext-dev improves from 19.64\% to 85.27\% in spatial alignment accuracy.
Meanwhile, FLUX.2-dev achieves an increase in DINO similarity from 0.5772 to 0.7956, accompanied by a reduction in LPIPS from 0.2567 to 0.1578.
These results demonstrate that AnomCraft enhances spatial instruction following and reference anomaly transfer while better preserving normal content.
More evaluations on seen/unseen references (Sec.~\ref{app_Seen_and_Unseen_Reference_Evaluation}) and user evaluation (Sec.~\ref{app_User_Evaluation}) are provided in the supplementary material.

\begin{table}[t]
  \centering
  \caption{Ablation of the AnomCraft pipeline on FLUX.2-dev.}
  \vspace{-0.3cm}
  \label{tab:pipeline_ablation}
  \setlength{\tabcolsep}{4pt}
  \scalebox{0.8}{
  \begin{tabular}{lccc}
    \toprule
    Data Construction Stage
    & Acc. (\%) $\uparrow$
    & DINO $\uparrow$
    & LPIPS $\downarrow$ \\
    \midrule
    Paired Normal Construction
    & 32.05 & 0.6143 & 0.1848 \\
    + Cross-Background Augmentation
    & 25.09 & 0.7801 & 0.1703 \\
    + Spatial Location Annotation
    & 62.05 & 0.7705 & 0.1656 \\
    \rowcolor{gray!10}
    + Multi-Location Augmentation
    & \textbf{90.98} & \textbf{0.7956} & \textbf{0.1578} \\
    \bottomrule
  \end{tabular}
  }
  \vspace{-0.6cm}
\end{table}

\begin{table*}[t]
\centering
\caption{
Downstream utility evaluation. Results are reported as the mean ± standard deviation (\%). Bold denotes the best results.
}
\vspace{-0.3cm}
\label{tab:downstream}
\setlength{\tabcolsep}{4.7pt}
\scalebox{0.92}{
\begin{tabular}{llccccc}
\toprule
Generative Paradigm & Method
& I-AUC $\uparrow$ & I-F1 $\uparrow$
& P-AUC $\uparrow$ & P-F1 $\uparrow$ & PRO $\uparrow$ \\
\midrule
\shortstack[l]{Defect-specific Learning}
& AnomalyDiffusion~\cite{AnomalyDiffusion}
& 94.4±0.3 & 94.4±0.2 & 95.3±0.5 & 57.3±3.0 & 92.2±1.0 \\
\midrule
Text Conditioning & AnomalyAny~\cite{AnomalyAny}
& 94.9±0.4 & 94.7±0.4 & 95.4±0.2 & 57.3±0.0 & 91.9±0.0 \\
\midrule
\multirow{2}{*}{\shortstack[l]{Mask-constrained Transfer}}
& TF-IDG~\cite{TF-IDG} & 95.1±0.1 & 94.5±0.1 & 95.9±0.0 & 59.0±0.0 & 91.8±0.0 \\
& O2MAG~\cite{O2MAG} & 94.5±0.2 & 94.6±0.1 & 95.6±0.0 & 59.1±0.1 & 92.0±0.0 \\
\midrule
& FLUX.2-klein-4B~\cite{FLUX.2}
& 88.9±0.2 & 92.8±0.3 & 95.2±0.0 & 51.7±0.0 & 87.6±0.0 \\
\rowcolor{gray!10}
\cellcolor{white} & FLUX.2-klein-4B + AnomCraft
& 93.3±0.2 & 94.7±0.0 & 96.3±0.0 & 59.6±0.1 & 92.2±0.0 \\
\addlinespace[3pt]
& FLUX.2-klein-9B~\cite{FLUX.2}
& 89.5±0.1 & 92.6±0.2 & 95.1±0.0 & 52.0±0.1 & 88.8±0.0 \\
\rowcolor{gray!10}
\cellcolor{white} & FLUX.2-klein-9B + AnomCraft
& 95.8±0.2 & \textbf{95.9±0.1} & \textbf{97.3±0.0}
& 63.6±0.0 & \textbf{93.6±0.0} \\
\addlinespace[3pt]
& FLUX.1-Kontext-dev~\cite{Flux.1_kontext}
& 88.1±0.3 & 91.3±0.1 & 96.0±0.0 & 50.9±0.1 & 90.8±0.0 \\
\rowcolor{gray!10}
\cellcolor{white} & FLUX.1-Kontext-dev + AnomCraft
& 95.8±0.2 & 95.7±0.0 & 97.0±0.0 & 62.7±0.1 & 93.5±0.0 \\
\addlinespace[3pt]
& Qwen-Image-Edit~\cite{Qwen-image}
& 88.8±0.3 & 92.2±0.1 & 95.9±0.0 & 53.2±0.1 & 87.9±0.1 \\
\rowcolor{gray!10}
\cellcolor{white} & Qwen-Image-Edit + AnomCraft
& 94.8±0.1 & 95.5±0.1 & 97.2±0.0 & 63.9±0.0
& \textbf{93.6±0.0} \\
\addlinespace[3pt]
& FLUX.2-dev~\cite{FLUX.2}
& 91.6±0.3 & 92.9±0.2 & 95.9±0.0 & 55.7±0.1 & 89.5±0.1 \\
\rowcolor{gray!10}
\cellcolor{white}
\multirow{-10}{*}{\shortstack[l]{Mask-free Transfer}}
& FLUX.2-dev + AnomCraft
& \textbf{96.1±0.1} & 95.8±0.0 & 97.1±0.0
& \textbf{64.1±0.0} & 93.4±0.0 \\
\bottomrule
\end{tabular}
}
\vspace{-0.51cm}
\end{table*}

\textbf{Qualitative Results.}
Fig.~\ref{fig:vis_1} compares different methods under five spatial instructions, where Ours denotes FLUX.2-dev adapted with AnomCraft.
Existing methods often fail to transfer anomalies accurately, follow spatial instructions, preserve reference appearances, or maintain normal content.
FLUX.1-Kontext-dev often fails to transfer reference anomalies, while FLUX.2-dev tends to generate reference-inconsistent defects.
In contrast, AnomCraft better follows spatial instructions while preserving reference appearances and normal content.
More results are provided in the supplementary material (Sec.~\ref{app_Additional_Qualitative_Results}).

\textbf{Data Construction Ablation.}
Tab.~\ref{tab:pipeline_ablation} reports the ablation study of the AnomCraft pipeline on FLUX.2-dev.
We draw three observations: \textbf{i)} Cross-Background Augmentation improves reference consistency but does not necessarily enhance spatial alignment; \textbf{ii)} Spatial Location Annotation significantly improves spatial alignment, highlighting the importance of explicit location supervision; and \textbf{iii)} Multi-Location Augmentation further improves all three aspects, demonstrating the benefit of associating identical normal images and anomaly references with different spatial targets.
Additional analysis of copy-paste behavior is provided in the supplementary material (Sec.~\ref{app_Copy_Paste_Behavior_Analysis}).

\subsection{Downstream Utility Evaluation}
As shown in Tab.~\ref{tab:downstream}, AnomCraft-adapted models consistently outperform their original counterparts across all five metrics.
These gains demonstrate that AnomCraft provides more effective training supervision for detecting and localizing real defects, rather than merely improving generation quality.
Furthermore, compared with representative methods from different anomaly generation paradigms, AnomCraft-adapted models achieve the best results across all five downstream metrics.
A possible explanation is that mask-free reference-guided generation allows more flexible variations in anomaly locations, shapes, and scales while preserving reference-specific appearances.
Such diversity may broaden the coverage of synthetic training data, thereby improving downstream performance.
We additionally report downstream evaluations excluding generation reference sources (Sec.~\ref{app_Reference_Excluded_Downstream_Evaluation}) and further excluding generator training sources (Sec.~\ref{app_Source_Disjoint Downstream_Evaluation}) in the supplementary material.

\begin{table}[ht]
  \centering
  \caption{Cross-dataset generalization from MVTec AD to VisA. Results are mean ± standard deviation (\%). Bold denotes the better result within each backbone pair.}
  \vspace{-0.3cm}
  \label{tab:visa_generalization}
  \setlength{\tabcolsep}{2pt}
  \scalebox{0.7}{
      \begin{tabular}{lccccc}
        \toprule
        Method
        & I-AUC$\uparrow$ & I-F1$\uparrow$
        & P-AUC$\uparrow$ & P-F1$\uparrow$ & PRO$\uparrow$ \\
        \midrule
        FLUX.2-klein-4B~\cite{FLUX.2}
        & 75.3±0.2 & 79.7±0.1 & 96.3±0.0 & 29.4±0.0 & 84.3±0.1 \\
        \rowcolor{gray!10}
        FLUX.2-klein-4B+AnomCraft
        & \textbf{75.7±0.3} & \textbf{79.8±0.1} & \textbf{96.5±0.0}
        & \textbf{32.3±0.2} & \textbf{87.3±0.1} \\
        \addlinespace
        FLUX.2-klein-9B~\cite{FLUX.2}
        & 74.2±0.2 & 79.1±0.1 & 96.2±0.0 & 29.6±0.1 & 83.4±0.1 \\
        \rowcolor{gray!10}
        FLUX.2-klein-9B+AnomCraft
        & \textbf{76.0±0.1} & \textbf{80.2±0.1} & \textbf{96.5±0.0}
        & \textbf{32.6±0.3} & \textbf{87.9±0.0} \\
        \addlinespace
        FLUX.1-Kontext-dev~\cite{Flux.1_kontext}
        & 76.2±0.1 & 80.4±0.1 & 96.4±0.0 & 32.6±0.2 & 84.6±0.1 \\
        \rowcolor{gray!10}
        FLUX.1-Kontext-dev+AnomCraft
        & \textbf{78.0±0.2} & \textbf{80.6±0.1} & \textbf{96.6±0.0}
        & \textbf{35.7±0.2} & \textbf{87.8±0.0} \\
        \addlinespace
        Qwen-Image-Edit~\cite{Qwen-image}
        & 74.2±0.1 & 79.6±0.1 & 95.8±0.0 & 29.7±0.1 & 81.4±0.1 \\
        \rowcolor{gray!10}
        Qwen-Image-Edit+AnomCraft
        & \textbf{76.8±0.3} & \textbf{80.5±0.1} & \textbf{96.6±0.0}
        & \textbf{33.3±0.2} & \textbf{87.7±0.1} \\
        \addlinespace
        FLUX.2-dev~\cite{FLUX.2}
        & 75.0±0.3 & 79.9±0.2 & 96.6±0.0 & 31.1±0.1 & 85.5±0.1 \\
        \rowcolor{gray!10}
        FLUX.2-dev+AnomCraft
        & \textbf{77.1±0.2} & \textbf{80.7±0.1} & \textbf{96.7±0.0}
        & \textbf{34.8±0.2} & \textbf{88.2±0.0} \\
        \bottomrule
      \end{tabular}
  }
  \vspace{-0.5cm}
\end{table}

\textbf{Cross-Dataset Generalization.}
To examine whether the benefits of synthesized data transfer beyond the source dataset, we directly evaluate anomaly detectors trained with MVTec AD synthetic samples on VisA~\cite{visa}, without any target-domain training.
As shown in Tab.~\ref{tab:visa_generalization}, AnomCraft consistently improves all five metrics across the evaluated backbones. The improvements are particularly evident in anomaly localization, where P-F1 increases by 2.9 to 3.7, accompanied by consistent gains in PRO.
For instance, Qwen-Image-Edit improves from 29.7 to 33.3 in P-F1 and from 81.4 to 87.7 in PRO.
These results demonstrate that the downstream benefits of AnomCraft-generated anomalies extend to cross-dataset evaluation, supporting the cross-dataset generalization of the resulting anomaly detectors.

%% file: sec/5_conclusion.tex
\section{Conclusion}
In this paper, we propose AnomCraft, a data pipeline and benchmark for mask-free reference-guided anomaly generation.
Through a four-stage data construction pipeline, AnomCraft enables pretrained image editing models to transfer reference-specific anomalies with flexible spatial control, without requiring predefined target masks.
The proposed benchmark systematically evaluates generation quality and downstream utility.
Experiments across five backbones demonstrate consistent gains in both aspects, with downstream benefits extending to other datasets.

\section*{Acknowledgements}
This research is supported by the RIE2025 Industry Alignment Fund – Industry Collaboration Projects (IAF-ICP) (Award I251E0048), as well as supported by Hyundai Motor Group Innovation Center Singapore, NTU Singapore, and the Agency for Science, Technology and Research (A*STAR) through Hyundai-NTU-A*STAR Corporate Lab.

%% file: sec/6_LLM.tex
\section*{LLM Usage Statement}
We use OpenAI ChatGPT to polish the manuscript's wording
and check grammar, and use OpenAI Codex to assist with writing
portions of the data construction code.

%% file: sec/X_suppl.tex
\clearpage
\setcounter{page}{1}
\maketitlesupplementary
\appendix

\section{Data Construction Details and Statistics}

\subsection{Paired Normal Construction}
\label{app_Paired_Normal Construction}
Reference-guided anomaly generation requires spatially aligned normal inputs and anomalous targets.
However, existing industrial anomaly datasets generally lack defect-free counterparts captured under the same scene and object conditions.
Directly pairing an anomalous image with an arbitrary normal sample may introduce unrelated differences in object appearance, pose, texture, and background, making it difficult for the model to distinguish anomaly modifications from normal content that should be preserved.
To address this issue, we reconstruct paired normal images by removing annotated defects from real anomalous images.

Specifically, we employ FLUX.1-Fill-dev to inpaint the annotated anomaly regions, using a unified removal instruction across all product categories:

\textit{``Fill the masked region with a seamless continuation of the immediately surrounding surface. Match only the local material, texture, color, lighting, and geometry.''}

\begin{figure}[t]
\centering{\includegraphics[width=\linewidth]{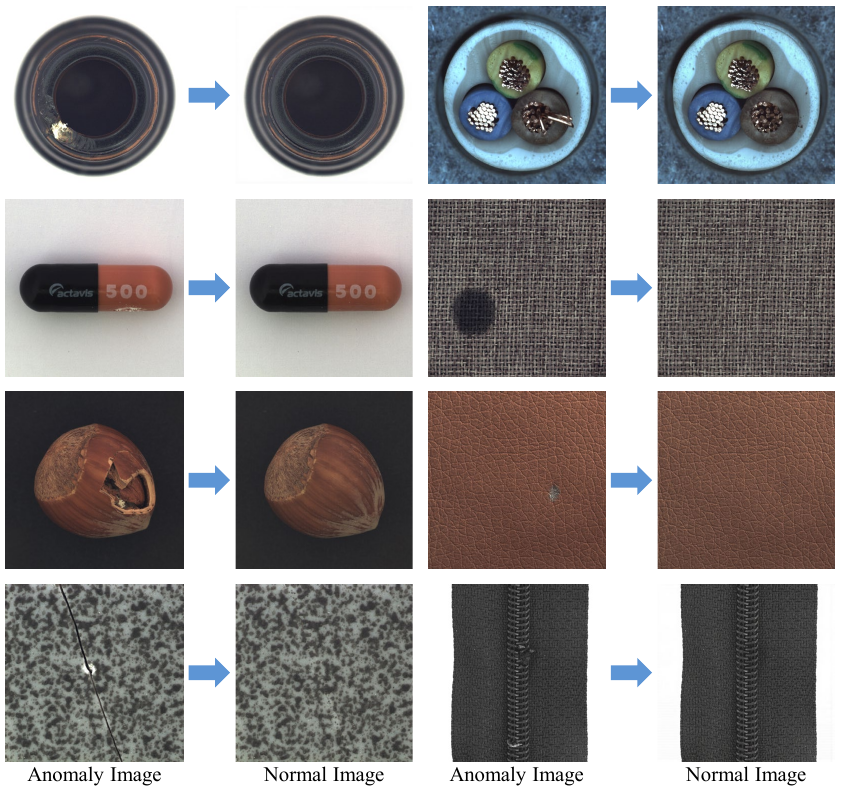}}
    \caption{Examples of paired normal construction. Anomaly images are converted into spatially aligned normal counterparts by removing defects through inpainting while preserving the surrounding normal content.
    }
    \label{fig:paired_normal}
\end{figure}

We use 50 inference steps with a guidance scale of 30.
For each source anomalous image, we generate four normal image candidates using random seeds of 0, 42, 2024, and 10086. In total, 1,258 source images yield 5,032 candidates.
We then screen these candidates based on effective defect removal, consistency with surrounding surface characteristics, and preservation of the original object structure and unaffected content.
At most one reconstructed normal image is retained per source image, resulting in 606 spatially aligned normal–anomaly pairs.
Representative examples of reconstructed normal images are shown in Fig.~\ref{fig:paired_normal}.

For each retained pair, the reconstructed image serves as the normal input, while the original anomaly image remains the training target.
We further extract an anomaly reference by cropping the bounding box enclosing all annotated defect pixels, with a 32-pixel padding to preserve surrounding context.
These paired images and anomaly references provide the foundation for subsequent data construction stages.
Notably, anomaly masks are used only during offline data construction and are not required as inputs for generation.

\begin{figure*}[t]
\centering{\includegraphics[width=\linewidth]{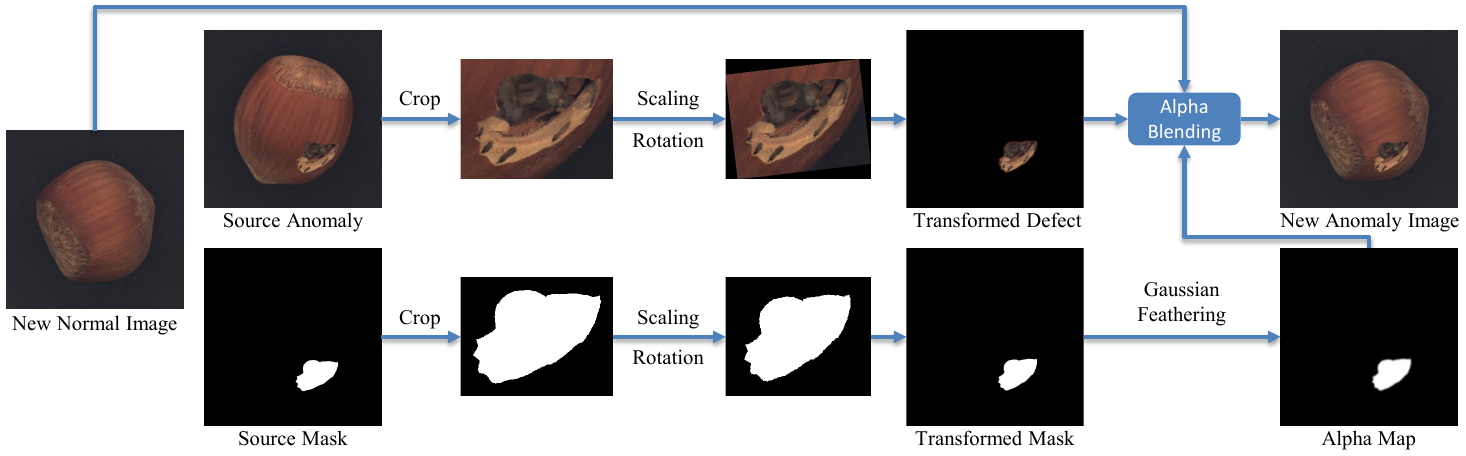}}
    \caption{Illustration of cross-background augmentation. The anomaly patch and its mask are first cropped from the source anomalous image, jointly transformed by scaling and rotation, and then blended onto a new normal background using an alpha map, producing a new anomaly image while preserving the reference anomaly appearance.
    }
    \label{fig:alpha_blend}
\end{figure*}

\subsection{Cross-Background Augmentation}
\label{app_Cross_Background_Augmentation}
Although the initial normal–anomaly pairs establish spatial correspondence, the anomaly reference and target originate from the same source image, sharing both defect appearance and surrounding background.
Such correlations may encourage the model to directly copy reference patches rather than transfer anomaly characteristics to different normal surfaces.
To mitigate this issue, we introduce cross-background augmentation, which preserves the anomaly reference while varying the target normal background.

Specifically, for each of the 606 initial samples, we select three additional normal images from the same product category, yielding 1,818 candidate background pairings.
The source anomaly patch and its annotation mask are jointly transformed with a random scaling factor in [0.9, 1.1] and a rotation angle in [-10$^\circ$, 10$^\circ$] before being placed onto a new normal background.
We then apply Gaussian feathering to the transformed mask to obtain an alpha map, which guides the blending of the anomaly patch with the target normal image.
This process preserves the source anomaly appearance while providing smooth transitions at the blending boundaries and maintaining the normal content outside the affected region.
The overall procedure is shown in Fig.~\ref{fig:alpha_blend}.

Importantly, the anomaly reference remains unchanged across different target backgrounds, encouraging the model to learn transferable defect appearances rather than fixed correspondences between reference and target images.
After quality screening, we retain 567 additional samples, along with the 606 initial pairs, yielding 1,173 training samples for subsequent spatial location annotation.

\subsection{Spatial Location Annotation}
\label{app_Spatial_Location_Annotation}
Spatial location annotation provides coarse location supervision for mask-free reference-guided anomaly generation.
However, the same anomaly may have different spatial interpretations under image-level and object-level coordinate frames.
Using absolute image coordinates alone may conflate the object's position within the image with the anomaly's location relative to the object.
Therefore, we adopt different coordinate frames according to the spatial characteristics of each product category.

Specifically, we use the entire image as the coordinate frame for nine categories: bottle, cable, carpet, grid, leather, metal nut, tile, wood, and zipper.
For capsule, hazelnut, pill, and toothbrush, we employ SAM 3 to segment the target object from the paired normal image, using the corresponding category name as the text prompt.
The resulting object bounding box, expanded with 2\% padding, defines the valid coordinate frame.
Based on the selected frame, we assign each anomaly to one of five mutually exclusive regions: top, bottom, left, right, or center, following the spatial partitioning scheme described in Sec. 3.1 of the main paper.

For anomalies associated with fixed object structures or covering extensive object regions, imposing location instructions may be inappropriate.
In particular, screw and transistor are treated as location-free categories.
For the remaining categories, we compute the coverage ratio between the bounding box enclosing all annotated anomaly pixels and the valid object region.
Specifically, the coverage ratio is defined as the intersection area between the defect bounding box and the object region, divided by the area of the object region.
For image-level coordinates, the object region corresponds to the entire image.
Samples with a coverage ratio exceeding 0.5 are retained without location annotations.
For location-conditioned samples, we use the following instruction:

\textit{``Add only the defect from image 2 into the \{location\} side of the corresponding object or surface in image 1.''}

Here, \textit{``\{location\}''} is replaced by one of the five spatial labels.
For location-free samples, the instruction is:

\textit{``Add only the defect from image 2 to the corresponding object or surface in image 1.''}

These instructions provide spatial guidance when applicable while avoiding inappropriate location constraints for structurally restricted or spatially extensive anomalies.

\subsection{Data Construction Statistics}
\label{app_Data_Construction_Statistics}
Tab.~\ref{tab:data_construction} summarizes the number of candidate and retained samples across the four stages of our data construction pipeline.
During paired normal construction, 1,258 source anomaly images produce 5,032 normal image candidates, from which 606 valid pairs are retained.
Cross-background augmentation subsequently generates 1,818 candidates, yielding 567 additional samples and increasing the dataset to 1,173 samples.
Spatial location annotation assigns location instructions to 1,033 samples, while the remaining 140 samples are retained without location constraints.
Finally, multi-location augmentation produces 5,165 candidates, of which 1,782 are retained, resulting in a total of 2,955 training samples.
Tab.~\ref{tab:location_distribution} reports the spatial location distribution of the final training dataset.
Among the 2,955 samples, 2,815 are location-conditioned and 140 are location-free, covering 15 categories and 60 product-defect combinations.

\textit{We will release the AnomCraft dataset and benchmark, training and inference code for all five backbones, and all generated outputs used in the experiments reported in this paper. We will also provide the downstream detector training and inference code, evaluation scripts, and complete experimental configurations to support reproduction.}

\begin{table*}[t]
    \centering
    \caption{Data construction statistics across the four sequential stages. Retention rates are computed relative to the number of generated candidates. Spatial location annotation assigns labels to existing samples without increasing the dataset size.}
    \label{tab:data_construction}
    \small
    \begin{tabular}{lccc}
        \toprule
        Data Construction Stage & Candidates / Inputs & Retained / Assigned & Cumulative \\
        \midrule
        Paired Normal Construction 
            & 5,032 & 606 (12.04\%) & 606 \\
        Cross-Background Augmentation
            & 1,818 & 567 (31.19\%) & 1,173 \\
        Spatial Location Annotation
            & 1,173 & 1,033 location-conditioned + 140 location-free & 1,173 \\
        Multi-Location Augmentation 
            & 5,165 & 1,782 (34.50\%) & 2,955 \\
        \bottomrule
    \end{tabular}
\end{table*}

\begin{table}[t]
    \centering
    \caption{Spatial location distribution of the final dataset.}
    \setlength{\tabcolsep}{15pt}
    \label{tab:location_distribution}
    \small
    \begin{tabular}{cc}
        \toprule
        Spatial Location & Number of Samples \\
        \midrule
        Top           & 508 \\
        Bottom        & 494 \\
        Left          & 587 \\
        Right         & 659 \\
        Center        & 567 \\
        Location-free & 140 \\
        \midrule
        \textbf{Total} & \textbf{2,955} \\
        \bottomrule
    \end{tabular}
\end{table}

\section{Anomaly Pseudo-Mask Extraction}
\label{app_Anomaly_Pseudo_Mask_Extraction}
\begin{figure}[t]
\centering{\includegraphics[width=\linewidth]{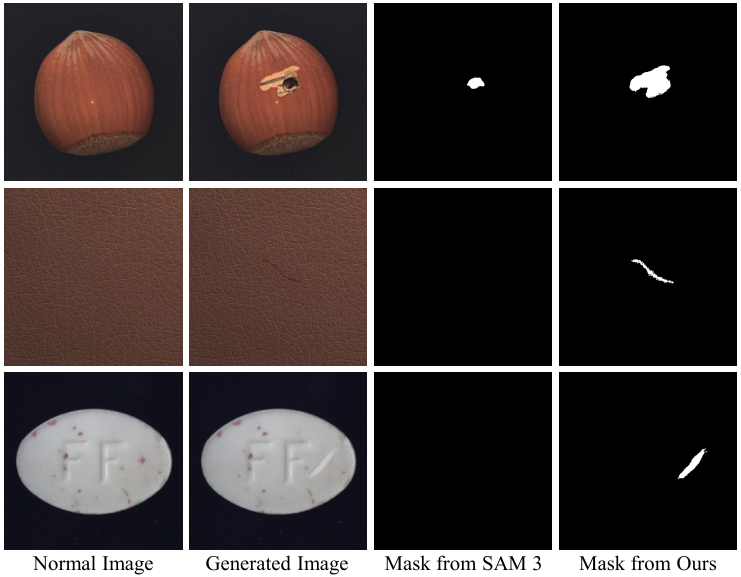}}
    \caption{Visual comparison of anomaly pseudo-mask extraction methods. SAM 3 produces incomplete segmentation or fails to detect subtle anomalies, whereas our difference-based method more effectively localizes the modified regions by comparing the normal and generated images.
    }
    \label{fig:mask}
    \vspace{-0.3cm}
\end{figure}

To support downstream anomaly detection and localization, generated anomalous images require corresponding anomaly masks.
A straightforward solution is to employ a pretrained large-scale segmentation foundation model, such as SAM 3, to predict anomaly regions.
However, our preliminary experiments reveal that SAM 3 fails to detect a substantial number of generated anomalies and frequently produces incomplete masks.
As illustrated in Fig.~\ref{fig:mask}, SAM 3 either captures only a small portion of the defect or entirely misses subtle anomalous regions.
One potential explanation is the domain gap between general-purpose segmentation and industrial anomaly localization.
While general-purpose segmentation models primarily focus on identifying objects and semantic regions, industrial defects often manifest as subtle, irregular, and localized appearance changes that may fall outside their learned distributions.
Consequently, directly applying such models may not provide sufficiently reliable pseudo-masks for generated anomalies.

Crucially, our generation pipeline naturally provides a spatially aligned normal input for each generated anomaly image.
This paired normal image serves as a direct reference for identifying anomaly-induced appearance changes, enabling us to extract pseudo-masks through simple pixel-wise differences without relying on an additional segmentation model.
Specifically, our extraction procedure consists of the following four steps.

\textbf{1. Difference Map Computation.}
Given a normal input image $I_n$ and its generated anomaly counterpart $I_a$, we first normalize their RGB values to [0,1] and compute the mean absolute difference across the three color channels:
\begin{equation*}
D(x,y) = \frac{1}{3}\sum_{c=1}^{3}
\left|I_a(x,y,c)-I_n(x,y,c)\right|.
\end{equation*}
This difference map measures local appearance changes introduced during anomaly generation.

\textbf{2. Initial Mask Construction.}
We obtain an initial binary mask by thresholding the difference map at 0.06:
\begin{equation*}
M_0(x,y) = \mathbb{I}[D(x,y)>0.06],
\end{equation*}
where $\mathbb{I}[\cdot]$ denotes the indicator function.
We then apply morphological closing with a $3\times3$ kernel and remove 8-connected components containing fewer than 32 pixels to suppress isolated changes.

\textbf{3. Constrained Region Growing.}
To recover subtle changes surrounding the detected regions, we iteratively expand the initial mask into neighboring pixels whose difference values exceed 0.03.
At each iteration, eligible pixels within the $3\times3$ neighborhood of the current mask are incorporated.
The expansion is performed for at most 32 iterations, while all pixels in the initial mask are preserved.

\begin{table*}[t]
  \centering
  \caption{
    Generation quality evaluation on the seen reference subset.
    Bold denotes the better result within each backbone pair.
  }
  \label{tab:seen_reference}
  \scalebox{1.0}{
  \begin{tabular}{lccccc}
    \toprule
    \multirow{2}{*}{Method}
      & Spatial Alignment
      & \multicolumn{2}{c}{Reference Consistency}
      & \multicolumn{2}{c}{Background Preservation} \\
    \cmidrule(lr){2-2}
    \cmidrule(lr){3-4}
    \cmidrule(lr){5-6}
      & Acc. (\%) $\uparrow$
      & DINO $\uparrow$
      & CLIP $\uparrow$
      & LPIPS $\downarrow$
      & PSNR (dB) $\uparrow$ \\
    \midrule

    FLUX.2-klein-4B~\cite{FLUX.2}
      & 33.38 & 0.5595 & 0.7971 & 0.2745 & 21.4012 \\
    \rowcolor{gray!10}
    FLUX.2-klein-4B + AnomCraft
      & \textbf{65.97} & \textbf{0.6885} & \textbf{0.8247}
      & \textbf{0.1807} & \textbf{31.0586} \\
    \addlinespace[3pt]

    FLUX.2-klein-9B~\cite{FLUX.2}
      & 51.95 & 0.5966 & 0.7859 & 0.2096 & 27.7939 \\
    \rowcolor{gray!10}
    FLUX.2-klein-9B + AnomCraft
      & \textbf{82.99} & \textbf{0.7058} & \textbf{0.8310}
      & \textbf{0.1647} & \textbf{32.6805} \\
    \addlinespace[3pt]

    FLUX.1-Kontext-dev~\cite{Flux.1_kontext}
      & 18.83 & 0.4798 & 0.7756 & 0.1983 & 26.3689 \\
    \rowcolor{gray!10}
    FLUX.1-Kontext-dev + AnomCraft
      & \textbf{85.97} & \textbf{0.7338} & \textbf{0.8496}
      & \textbf{0.1650} & \textbf{34.9092} \\
    \addlinespace[3pt]

    Qwen-Image-Edit~\cite{Qwen-image}
      & 44.68 & 0.5148 & 0.7612 & 0.3186 & 20.1953 \\
    \rowcolor{gray!10}
    Qwen-Image-Edit + AnomCraft
      & \textbf{90.13} & \textbf{0.7639} & \textbf{0.8631}
      & \textbf{0.1742} & \textbf{35.1458} \\
    \addlinespace[3pt]

    FLUX.2-dev~\cite{FLUX.2}
      & 63.12 & 0.5803 & 0.7784 & 0.2501 & 26.0694 \\
    \rowcolor{gray!10}
    FLUX.2-dev + AnomCraft
      & \textbf{90.26} & \textbf{0.8044} & \textbf{0.8793}
      & \textbf{0.1617} & \textbf{35.6925} \\
    \bottomrule
  \end{tabular}
  }
\end{table*}

\begin{table*}[t]
  \centering
  \caption{
    Generation quality evaluation on the unseen reference subset.
    Bold denotes the better result within each backbone pair.
  }
  \label{tab:unseen_reference}
  \scalebox{1.0}{
  \begin{tabular}{lccccc}
    \toprule
    \multirow{2}{*}{Method}
      & Spatial Alignment
      & \multicolumn{2}{c}{Reference Consistency}
      & \multicolumn{2}{c}{Background Preservation} \\
    \cmidrule(lr){2-2}
    \cmidrule(lr){3-4}
    \cmidrule(lr){5-6}
      & Acc. (\%) $\uparrow$
      & DINO $\uparrow$
      & CLIP $\uparrow$
      & LPIPS $\downarrow$
      & PSNR (dB) $\uparrow$ \\
    \midrule

    FLUX.2-klein-4B~\cite{FLUX.2}
      & 51.14 & 0.5901 & 0.8059 & 0.2563 & 26.9767 \\
    \rowcolor{gray!10}
    FLUX.2-klein-4B + AnomCraft
      & \textbf{73.43} & \textbf{0.7087} & \textbf{0.8442}
      & \textbf{0.1689} & \textbf{31.6223} \\
    \addlinespace[3pt]

    FLUX.2-klein-9B~\cite{FLUX.2}
      & 53.71 & 0.6076 & 0.8101 & 0.2096 & 27.8760 \\
    \rowcolor{gray!10}
    FLUX.2-klein-9B + AnomCraft
      & \textbf{91.43} & \textbf{0.7453} & \textbf{0.8507}
      & \textbf{0.1545} & \textbf{33.6250} \\
    \addlinespace[3pt]

    FLUX.1-Kontext-dev~\cite{Flux.1_kontext}
      & 21.43 & 0.4815 & 0.7803 & 0.1873 & 29.4017 \\
    \rowcolor{gray!10}
    FLUX.1-Kontext-dev + AnomCraft
      & \textbf{83.71} & \textbf{0.7085} & \textbf{0.8351}
      & \textbf{0.1555} & \textbf{35.6880} \\
    \addlinespace[3pt]

    Qwen-Image-Edit~\cite{Qwen-image}
      & 36.86 & 0.4604 & 0.7027 & 0.2635 & 24.4552 \\
    \rowcolor{gray!10}
    Qwen-Image-Edit + AnomCraft
      & \textbf{94.29} & \textbf{0.7557} & \textbf{0.8638}
      & \textbf{0.1618} & \textbf{37.0264} \\
    \addlinespace[3pt]

    FLUX.2-dev~\cite{FLUX.2}
      & 60.86 & 0.5727 & 0.7990 & 0.2665 & 25.7483 \\
    \rowcolor{gray!10}
    FLUX.2-dev + AnomCraft
      & \textbf{92.57} & \textbf{0.7825} & \textbf{0.8718}
      & \textbf{0.1518} & \textbf{37.1335} \\
    \bottomrule
  \end{tabular}
  }
  \vspace{-0.5cm}
\end{table*}

\textbf{4. Hole Filling.}
Finally, we identify enclosed background regions using 4-connectivity.
A hole is filled only if it does not touch the image boundary, is adjacent to a single foreground component, and its area does not exceed both 64 pixels and 2\% of the corresponding foreground component area.
This step fills small internal gaps without indiscriminately merging distinct regions.

As illustrated in Fig.~\ref{fig:mask}, our difference-based approach provides more complete anomaly localization in the presented examples, including subtle defects missed by SAM 3.
Beyond these qualitative improvements, another major advantage of our approach is its computational efficiency.
Unlike model-based mask prediction methods, our rule-based procedure requires neither training nor inference of an additional segmentation model.
Instead, it relies entirely on lightweight pixel-wise operations and morphological processing, avoiding the computational overhead associated with model-based mask prediction.
Moreover, the entire extraction procedure operates directly on the paired normal and generated images, without requiring anomaly references or spatial location instructions.

\textbf{Reliability Evaluation.}
To assess the reliability of pseudo-mask extraction, we sample 50 generated outputs from each of the ten evaluated models, yielding 500 samples.
Five evaluators inspect the normal input, generated image, and extracted pseudo-mask, and answer Yes or No to the question: \textit{``Does the pseudo-mask accurately delineate the modified regions in the generated image?''}
The approval rate, averaged across evaluators and samples, reaches 93\%, supporting the reliability of the extracted pseudo-masks.

\begin{figure*}[t]
\centering{\includegraphics[width=\linewidth]{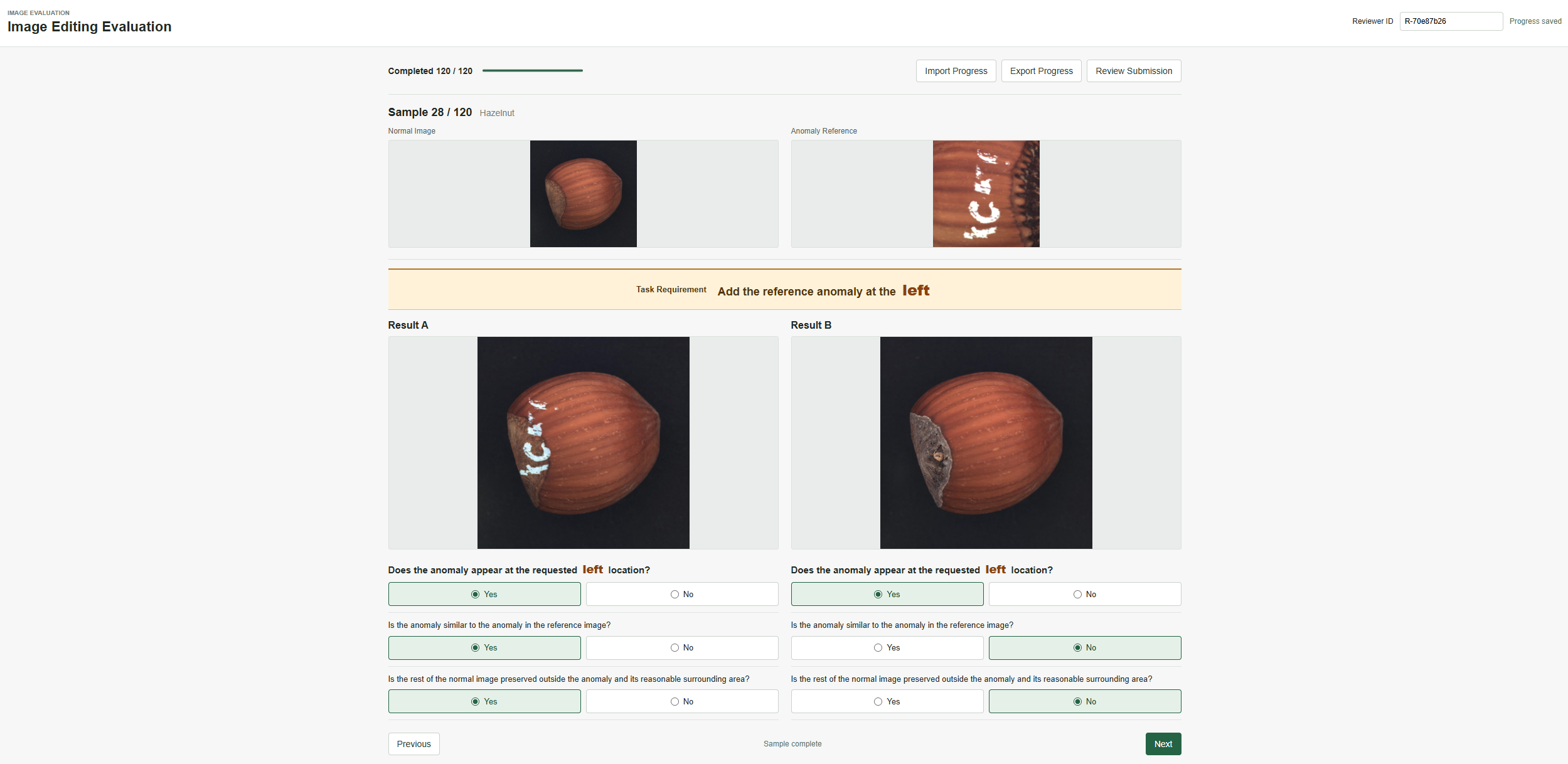}}
    \caption{Interface of the user evaluation. Each task presents a normal input image, an anomaly reference, a spatial instruction (when applicable), and two anonymized generated outputs. Evaluators independently assess each output in terms of spatial alignment, reference consistency, and background preservation using binary Yes/No judgments.
    }
    \label{fig:user_study}
\end{figure*}

\section{Additional Quantitative Results}

\subsection{Seen and Unseen Reference Evaluation}
\label{app_Seen_and_Unseen_Reference_Evaluation}
To investigate whether the improvements brought by AnomCraft extend beyond anomaly references encountered during model adaptation, we divide the benchmark into seen and unseen reference subsets.
Specifically, a reference is considered \textit{seen} if its source anomalous image was used in constructing the AnomCraft training dataset, and \textit{unseen} otherwise.
This distinction concerns the reference sources used during task adaptation rather than the unknown pretraining data of the foundation models.
Among the 292 distinct anomaly references in the benchmark, 135 are seen and 157 are unseen, corresponding to 886 and 594 generation tasks, respectively.
We evaluate each pretrained backbone and its AnomCraft-adapted counterpart separately on both subsets using the same generation quality metrics as in the main paper.
Spatial alignment is evaluated only on location-conditioned tasks.

Tab.~\ref{tab:seen_reference} and Tab.~\ref{tab:unseen_reference} present the generation quality results on the seen and unseen reference subsets, respectively.
Across all five backbones, AnomCraft consistently improves spatial alignment, reference consistency, and background preservation in both subsets.
Notably, the improvements remain substantial on the unseen reference subset, where spatial alignment increases by 22.29 to 62.28 percentage points across the five backbones.
For example, Qwen-Image-Edit improves from 36.86\% to 94.29\% in spatial alignment and from 0.4604 to 0.7557 in DINO similarity, while reducing background LPIPS from 0.2635 to 0.1618.
Similar improvements are observed in reference consistency and background preservation across the other backbones.
These results demonstrate that the benefits of AnomCraft are not restricted to previously encountered reference sources, supporting its ability to transfer anomaly characteristics from unseen references while preserving normal image content.

\begin{table*}[t]
  \centering
  \caption{
    User evaluation results before and after AnomCraft adaptation.
    All values are approval rates (\%) averaged over five evaluators.
    Bold denotes the better result within each backbone pair.
  }
  \label{tab:user_evaluation}
  \scalebox{0.95}{
  \begin{tabular}{lcccc}
    \toprule
    \multirow{2}{*}{Method}
      & \multicolumn{3}{c}{Individual Approval Rates}
      & \multirow{2}{*}{JSR $\uparrow$} \\
    \cmidrule(lr){2-4}
      & Spatial Alignment $\uparrow$
      & Reference Consistency $\uparrow$
      & Background Preservation $\uparrow$
      & \\
    \midrule

    FLUX.2-klein-4B~\cite{FLUX.2}
      & 47.62 & 5.83 & 23.33 & 1.59 \\
    \rowcolor{gray!10}
    FLUX.2-klein-4B + AnomCraft
      & \textbf{80.95} & \textbf{64.50}
      & \textbf{83.17} & \textbf{63.17} \\
    \addlinespace[3pt]

    FLUX.2-klein-9B~\cite{FLUX.2}
      & 59.68 & 14.00 & 49.67 & 6.35 \\
    \rowcolor{gray!10}
    FLUX.2-klein-9B + AnomCraft
      & \textbf{85.71} & \textbf{70.33}
      & \textbf{90.50} & \textbf{67.30} \\
    \addlinespace[3pt]

    FLUX.1-Kontext-dev~\cite{Flux.1_kontext}
      & 15.87 & 2.17 & 47.83 & 0.00 \\
    \rowcolor{gray!10}
    FLUX.1-Kontext-dev + AnomCraft
      & \textbf{82.54} & \textbf{71.50}
      & \textbf{90.33} & \textbf{69.52} \\
    \addlinespace[3pt]

    Qwen-Image-Edit~\cite{Qwen-image}
      & 50.16 & 2.83 & 24.00 & 3.17 \\
    \rowcolor{gray!10}
    Qwen-Image-Edit + AnomCraft
      & \textbf{93.65} & \textbf{79.67}
      & \textbf{88.67} & \textbf{76.19} \\
    \addlinespace[3pt]

    FLUX.2-dev~\cite{FLUX.2}
      & 74.60 & 10.83 & 45.00 & 4.76 \\
    \rowcolor{gray!10}
    FLUX.2-dev + AnomCraft
      & \textbf{95.24} & \textbf{82.50}
      & \textbf{94.17} & \textbf{81.27} \\
    \bottomrule
  \end{tabular}
  }
\end{table*}

\subsection{User Evaluation}
\label{app_User_Evaluation}
To complement the automatic generation quality metrics, we conduct a user evaluation to assess whether generated anomalies satisfy the intended editing requirements from a perceptual perspective.
The evaluation focuses on spatial alignment, reference consistency, and background preservation across five pretrained backbones and their AnomCraft-adapted counterparts.

\subsubsection{Evaluation Protocol}
We randomly select eight generation tasks without replacement from each of the 15 product categories in the fixed benchmark, resulting in 120 evaluation tasks.
All five backbone pairs are evaluated using the same set of tasks.
For each task, the evaluation interface presents the normal input image, anomaly reference, task instruction, and two anonymized outputs generated by the pretrained backbone and its AnomCraft-adapted counterpart.
The left–right placement of the two outputs and the order of evaluation questions are randomized to reduce presentation bias.
The evaluation interface is illustrated in Fig.~\ref{fig:user_study}.

Five evaluators independently assess each generated output along three dimensions:
\begin{itemize}
    \item \textbf{Spatial Alignment:} Does the generated anomaly appear in the specified spatial region? This question is presented only for location-conditioned tasks.
    \item \textbf{Reference Consistency:} Does the generated anomaly visually resemble the defect shown in the reference image?
    \item \textbf{Background Preservation:} Is the original normal content preserved outside the anomaly region and its immediate surroundings?
\end{itemize}

Each question requires a binary Yes/No response.
Importantly, evaluators assess each output independently rather than being forced to select the better result between the two models.
The approval rate for each dimension is computed by averaging the corresponding binary judgments across evaluators and applicable tasks.

\subsubsection{Evaluation Results}
Tab.~\ref{tab:user_evaluation} summarizes the user evaluation results for the five backbones before and after AnomCraft adaptation.
Across all models, AnomCraft consistently improves the approval rates for spatial alignment, reference consistency, and background preservation.
These findings are consistent with the automatic evaluation results, providing additional perceptual evidence for the effectiveness of AnomCraft.

\subsubsection{Joint Success Rate}
Although individual approval rates reflect performance along different dimensions, they do not directly indicate whether a generated image simultaneously satisfies all editing requirements.
We therefore introduce the Joint Success Rate (JSR), which counts an evaluation as successful only when the same evaluator confirms correct spatial alignment, reference consistency, and background preservation for the same generated output.
Let $L_{i,r}$, $R_{i,r}$, and $B_{i,r}$ denote the binary judgments of evaluator $r$ for generated output $i$ regarding spatial alignment, reference consistency, and background preservation, respectively.
The joint success indicator is defined as
\begin{equation*}
S_{i,r} = L_{i,r} R_{i,r} B_{i,r}.
\end{equation*}
The overall JSR is computed as
\begin{equation*}
\text{JSR}
=
\frac{100}{K|\mathcal{H}_{\text{loc}}|}
\sum_{r=1}^{K}
\sum_{i\in\mathcal{H}_{\text{loc}}}
S_{i,r},
\end{equation*}
where $K=5$ is the number of evaluators and $\mathcal{H}_{\text{loc}}$ denotes the subset of location-conditioned evaluation tasks.
Location-free tasks are excluded because spatial alignment cannot be assessed.
As shown in Tab.~\ref{tab:user_evaluation}, AnomCraft substantially improves JSR across all five backbones, increasing it from 0.00\%–6.35\% for the pretrained models to 63.17\%–81.27\% after adaptation.
In particular, FLUX.2-dev achieves a JSR of 81.27\%, compared with only 4.76\% before adaptation, representing an improvement of 76.51 percentage points.
These results demonstrate that AnomCraft not only improves individual evaluation dimensions but also increases the likelihood that a single generated image satisfies all three editing requirements simultaneously.

\begin{table}[t]
  \centering
  \caption{
    Copy-paste behavior analysis using FLUX.2-dev.
    Bold denotes the best result.
  }
  \label{tab:copy_paste}
  \setlength{\tabcolsep}{3pt}
  \scalebox{0.6}{
  \begin{tabular}{lccc}
    \toprule
    \multirow{2}{*}{Training Data}
      & \shortstack{Anomaly Editing}
      & \shortstack{Non-Copy-Paste }
      & \shortstack{Copy-Paste Rate} \\
      & Rate (\%) $\uparrow$
      & Editing Rate (\%) $\uparrow$
      & (Edited Samples) (\%) $\downarrow$ \\
    \midrule

    Initial Paired Data
      & 55.83 & 5.83 & 89.55 \\

    + Cross-Background Augmentation
      & \textbf{100.00}
      & \textbf{86.67}
      & \textbf{13.33} \\

    \bottomrule
  \end{tabular}
  }
\end{table}

\begin{table*}[t]
  \centering
  \caption{
    Downstream anomaly detection and localization performance
    on the MVTec AD test subset excluding the 292 reference-source images.
    Results are reported as mean $\pm$ standard deviation (\%).
    Bold denotes the better result within each backbone pair.
  }
  \label{tab:reference_excluded_downstream}
  \setlength{\tabcolsep}{13pt}
  \scalebox{1.0}{
  \begin{tabular}{lccccc}
    \toprule
        Method
      & I-AUC $\uparrow$
      & I-F1 $\uparrow$
      & P-AUC $\uparrow$
      & P-F1 $\uparrow$
      & PRO $\uparrow$ \\
    \midrule

    FLUX.2-klein-4B~\cite{FLUX.2}
      & 88.0$\pm$0.2 & 90.8$\pm$0.2 & 95.3$\pm$0.0
      & 50.9$\pm$0.1 & 87.7$\pm$0.0 \\
    \rowcolor{gray!10}
    FLUX.2-klein-4B + AnomCraft
      & \textbf{92.9$\pm$0.1} & \textbf{93.4$\pm$0.2}
      & \textbf{96.3$\pm$0.0} & \textbf{58.1$\pm$0.1}
      & \textbf{92.0$\pm$0.0} \\
    \addlinespace[3pt]

    FLUX.2-klein-9B~\cite{FLUX.2}
      & 88.8$\pm$0.1 & 90.6$\pm$0.4 & 95.1$\pm$0.0
      & 51.3$\pm$0.1 & 89.0$\pm$0.0 \\
    \rowcolor{gray!10}
    FLUX.2-klein-9B + AnomCraft
      & \textbf{95.3$\pm$0.2} & \textbf{94.9$\pm$0.2}
      & \textbf{97.2$\pm$0.0} & \textbf{62.4$\pm$0.0}
      & \textbf{93.4$\pm$0.0} \\
    \addlinespace[3pt]

    FLUX.1-Kontext-dev~\cite{Flux.1_kontext}
      & 88.0$\pm$0.3 & 89.4$\pm$0.2 & 96.2$\pm$0.0
      & 50.4$\pm$0.1 & 90.9$\pm$0.0 \\
    \rowcolor{gray!10}
    FLUX.1-Kontext-dev + AnomCraft
      & \textbf{95.3$\pm$0.2} & \textbf{94.4$\pm$0.1}
      & \textbf{97.1$\pm$0.0} & \textbf{61.5$\pm$0.1}
      & \textbf{93.5$\pm$0.0} \\
    \addlinespace[3pt]

    Qwen-Image-Edit~\cite{Qwen-image}
      & 88.5$\pm$0.2 & 90.4$\pm$0.3 & 95.9$\pm$0.0
      & 52.2$\pm$0.1 & 88.1$\pm$0.1 \\
    \rowcolor{gray!10}
    Qwen-Image-Edit + AnomCraft
      & \textbf{94.1$\pm$0.1} & \textbf{94.1$\pm$0.1}
      & \textbf{97.1$\pm$0.0} & \textbf{62.5$\pm$0.0}
      & \textbf{93.5$\pm$0.0} \\
    \addlinespace[3pt]

    FLUX.2-dev~\cite{FLUX.2}
      & 91.1$\pm$0.3 & 90.8$\pm$0.3 & 95.9$\pm$0.0
      & 55.0$\pm$0.1 & 89.8$\pm$0.1 \\
    \rowcolor{gray!10}
    FLUX.2-dev + AnomCraft
      & \textbf{95.5$\pm$0.1} & \textbf{94.7$\pm$0.1}
      & \textbf{97.1$\pm$0.0} & \textbf{62.4$\pm$0.1}
      & \textbf{93.3$\pm$0.0} \\
    \bottomrule
  \end{tabular}
  }
\end{table*}

\begin{table*}[t]
  \centering
  \caption{
    Downstream anomaly detection and localization performance
    on the source-disjoint MVTec AD test subset of 721 images,
    excluding all source images used for generation references
    and generator training data construction.
    Results are reported as mean $\pm$ standard deviation (\%).
    Bold denotes the better result within each backbone pair.
  }
  \label{tab:source_disjoint_downstream}
  \setlength{\tabcolsep}{13pt}
  \scalebox{1.0}{
  \begin{tabular}{lccccc}
    \toprule
        Method
      & I-AUC $\uparrow$
      & I-F1 $\uparrow$
      & P-AUC $\uparrow$
      & P-F1 $\uparrow$
      & PRO $\uparrow$ \\
    \midrule

    FLUX.2-klein-4B~\cite{FLUX.2}
      & 89.3$\pm$0.4 & 91.7$\pm$0.1 & 94.8$\pm$0.0
      & 52.9$\pm$0.0 & 86.3$\pm$0.1 \\
    \rowcolor{gray!10}
    FLUX.2-klein-4B + AnomCraft
      & \textbf{93.8$\pm$0.1} & \textbf{93.9$\pm$0.2}
      & \textbf{95.6$\pm$0.0} & \textbf{58.6$\pm$0.1}
      & \textbf{90.5$\pm$0.0} \\
    \addlinespace[3pt]

    FLUX.2-klein-9B~\cite{FLUX.2}
      & 88.5$\pm$0.4 & 90.8$\pm$0.2 & 94.5$\pm$0.0
      & 53.4$\pm$0.1 & 87.4$\pm$0.0 \\
    \rowcolor{gray!10}
    FLUX.2-klein-9B + AnomCraft
      & \textbf{96.2$\pm$0.2} & \textbf{96.3$\pm$0.4}
      & \textbf{96.8$\pm$0.0} & \textbf{62.6$\pm$0.1}
      & \textbf{92.2$\pm$0.0} \\
    \addlinespace[3pt]

    FLUX.1-Kontext-dev~\cite{Flux.1_kontext}
      & 90.9$\pm$0.5 & 91.2$\pm$0.3 & 95.5$\pm$0.0
      & 51.8$\pm$0.1 & 89.1$\pm$0.0 \\
    \rowcolor{gray!10}
    FLUX.1-Kontext-dev + AnomCraft
      & \textbf{94.8$\pm$0.2} & \textbf{94.6$\pm$0.2}
      & \textbf{96.6$\pm$0.0} & \textbf{60.7$\pm$0.1}
      & \textbf{92.4$\pm$0.0} \\
    \addlinespace[3pt]

    Qwen-Image-Edit~\cite{Qwen-image}
      & 89.0$\pm$0.4 & 92.1$\pm$0.3 & 95.2$\pm$0.0
      & 54.0$\pm$0.1 & 86.6$\pm$0.1 \\
    \rowcolor{gray!10}
    Qwen-Image-Edit + AnomCraft
      & \textbf{93.9$\pm$0.1} & \textbf{94.2$\pm$0.3}
      & \textbf{96.6$\pm$0.0} & \textbf{62.2$\pm$0.1}
      & \textbf{92.3$\pm$0.0} \\
    \addlinespace[3pt]

    FLUX.2-dev~\cite{FLUX.2}
      & 93.5$\pm$0.3 & 91.6$\pm$0.4 & 95.3$\pm$0.0
      & 55.4$\pm$0.1 & 88.6$\pm$0.1 \\
    \rowcolor{gray!10}
    FLUX.2-dev + AnomCraft
      & \textbf{95.1$\pm$0.1} & \textbf{94.6$\pm$0.2}
      & \textbf{96.6$\pm$0.0} & \textbf{62.3$\pm$0.1}
      & \textbf{92.2$\pm$0.0} \\
    \bottomrule
  \end{tabular}
  }
\end{table*}

\subsection{Copy-Paste Behavior Analysis}
\label{app_Copy_Paste_Behavior_Analysis}
The initial paired normal–anomaly data may encourage models to learn a shortcut by directly copying the reference defect together with its surrounding background, rather than transferring the defect appearance to the target normal surface.
To investigate whether cross-background augmentation alleviates this behavior, we compare FLUX.2-dev adapted using the initial paired data with its counterpart adapted after cross-background augmentation.
Both models are evaluated on the same 120 generation tasks, with the same five evaluators assessing their generated results.
We manually assess the generated results using three measures: (1) Anomaly Editing Rate, the proportion of outputs exhibiting an anomaly edit; (2) Non-Copy-Paste Editing Rate, the proportion of outputs exhibiting an anomaly edit without directly copying the surrounding reference background; and (3) Copy-Paste Rate among Edited Samples, the proportion of outputs with anomaly edits that also exhibit copying of the surrounding reference background.

As shown in Tab.~\ref{tab:copy_paste}, introducing cross-background augmentation increases the anomaly editing rate from 55.83\% to 100.00\%, while the non-copy-paste editing rate rises substantially from 5.83\% to 86.67\%.
More importantly, the proportion of copy-paste behavior among edited samples decreases from 89.55\% to 13.33\%.
These results suggest that cross-background augmentation helps models learn to transfer reference-specific defect appearances across different normal backgrounds, rather than relying on direct copying of the reference context.

\subsection{Reference-Excluded Downstream Evaluation}
\label{app_Reference_Excluded_Downstream_Evaluation}
To further examine whether the downstream benefits of AnomCraft persist after excluding images used as anomaly reference sources, we conduct an additional evaluation on a reduced MVTec AD test set.
Specifically, we remove the 292 original anomalous images from which the benchmark anomaly references were extracted.
This leaves 1,433 real test images.
We evaluate all five pretrained backbones and their AnomCraft-adapted counterparts on this identical test subset.
Importantly, we only re-evaluate the existing detectors on the reduced test set without retraining.

As shown in Tab.~\ref{tab:reference_excluded_downstream}, AnomCraft consistently improves all five downstream metrics across all five backbones, even after excluding the reference-source images.
These results demonstrate that the downstream improvements brought by AnomCraft are not limited to the reference-source images and remain substantial on the reduced test set.

\subsection{Source-Disjoint Downstream Evaluation}
\label{app_Source_Disjoint Downstream_Evaluation}
The evaluation in Sec.~\ref{app_Reference_Excluded_Downstream_Evaluation} excludes the source images of all generation references, removing the direct source overlap introduced by reference-guided synthesis.
However, one may still question whether exposure to other source images during generator training could indirectly benefit the downstream detector through the synthesized training data.
Although the cross-dataset evaluation on VisA already demonstrates downstream gains on a separate dataset without target-domain training, we additionally examine this concern within MVTec AD under a stricter protocol.

Starting from the reference-excluded subset, we further remove all source images used to construct the generator training data, including both anomalous images and normal backgrounds, leaving 721 test images.
We re-evaluate the existing anomaly detectors on this subset without retraining.
As shown in Tab.~\ref{tab:source_disjoint_downstream}, AnomCraft consistently improves all five evaluation metrics across all five backbones, confirming that its downstream benefits persist even when the test images are disjoint from both generation references and generator training sources.

\section{Additional Qualitative Results}
\label{app_Additional_Qualitative_Results}
\begin{figure*}[t]
\centering{\includegraphics[width=\linewidth]{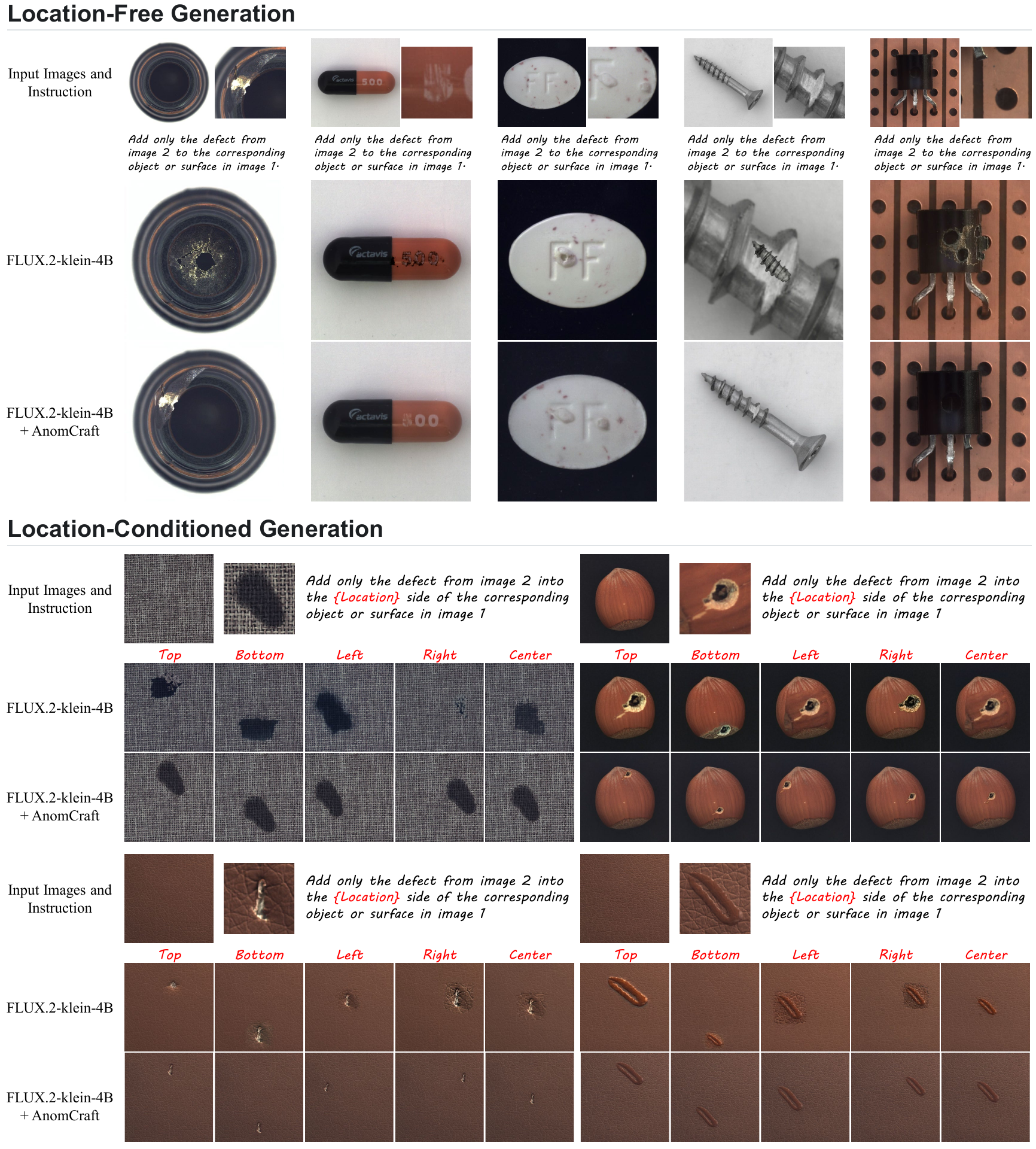}}
    \caption{Additional qualitative results for FLUX.2-klein-4B before and after AnomCraft adaptation. The upper panel shows location-free generation, while the lower panel presents location-conditioned generation under five spatial instructions. Each example includes the normal input, anomaly reference, and corresponding generation results.
    }
    \label{fig:vis_flux2_4b}
\end{figure*}

\begin{figure*}[t]
\centering{\includegraphics[width=\linewidth]{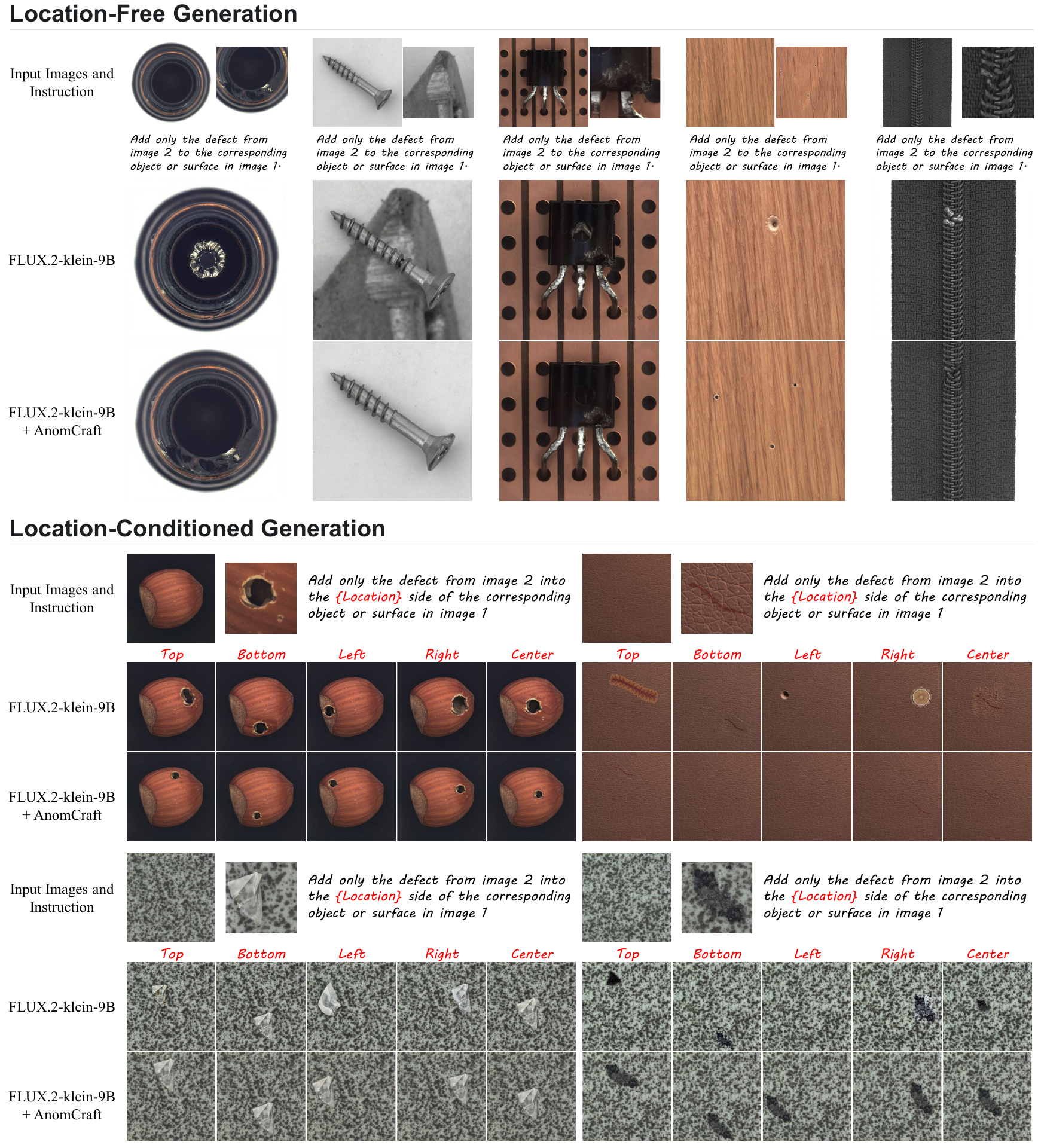}}
    \caption{Additional qualitative results for FLUX.2-klein-9B before and after AnomCraft adaptation. The upper panel shows location-free generation, while the lower panel presents location-conditioned generation under five spatial instructions. Each example includes the normal input, anomaly reference, and corresponding generation results.
    }
    \label{fig:vis_flux2_9b}
\end{figure*}

\begin{figure*}[t]
\centering{\includegraphics[width=\linewidth]{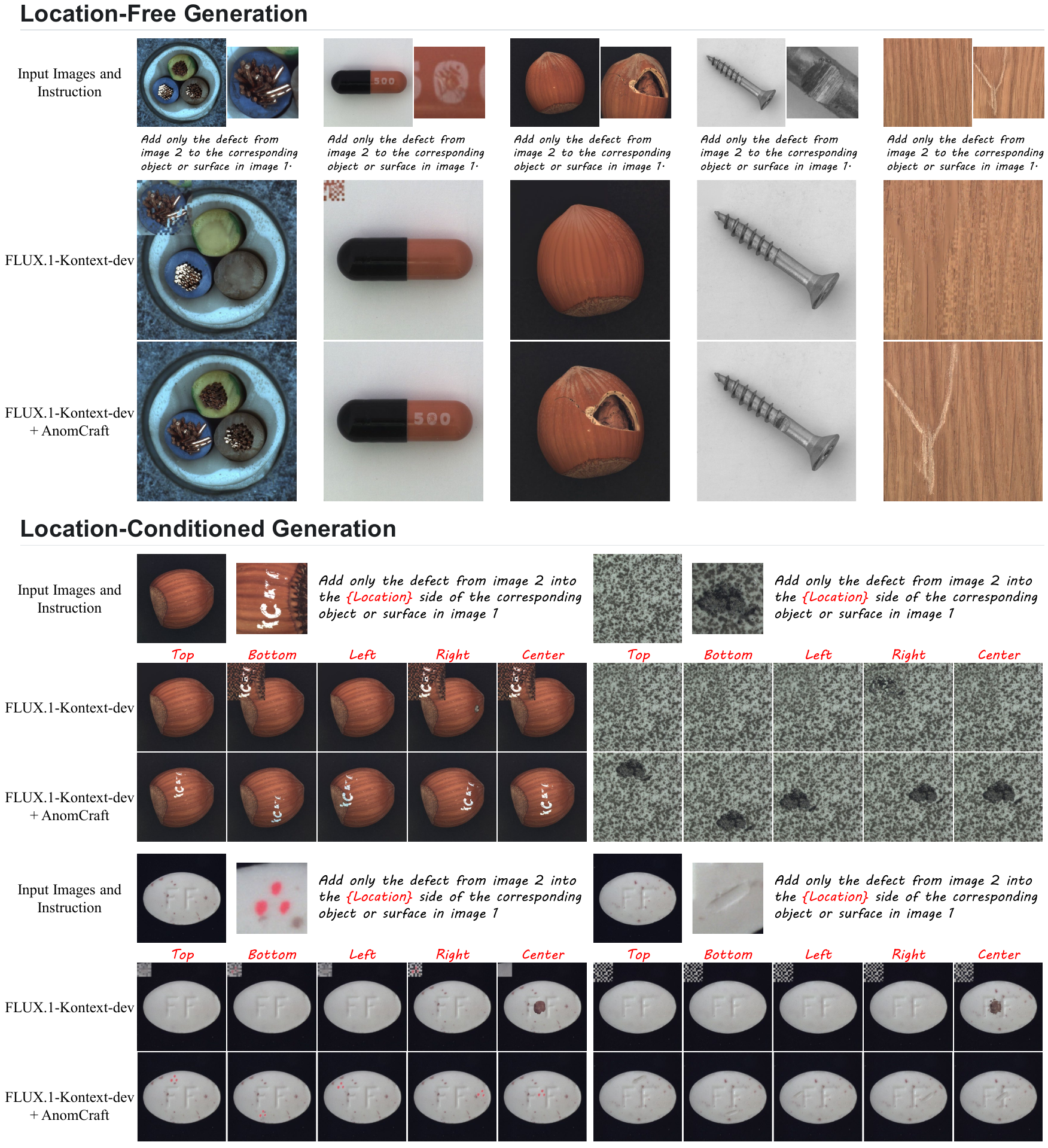}}
    \caption{Additional qualitative results for FLUX.1-Kontext-dev before and after AnomCraft adaptation. The upper panel shows location-free generation, while the lower panel presents location-conditioned generation under five spatial instructions. Each example includes the normal input, anomaly reference, and corresponding generation results.
    }
    \label{fig:vis_flux1_kontext}
\end{figure*}

\begin{figure*}[t]
\centering{\includegraphics[width=\linewidth]{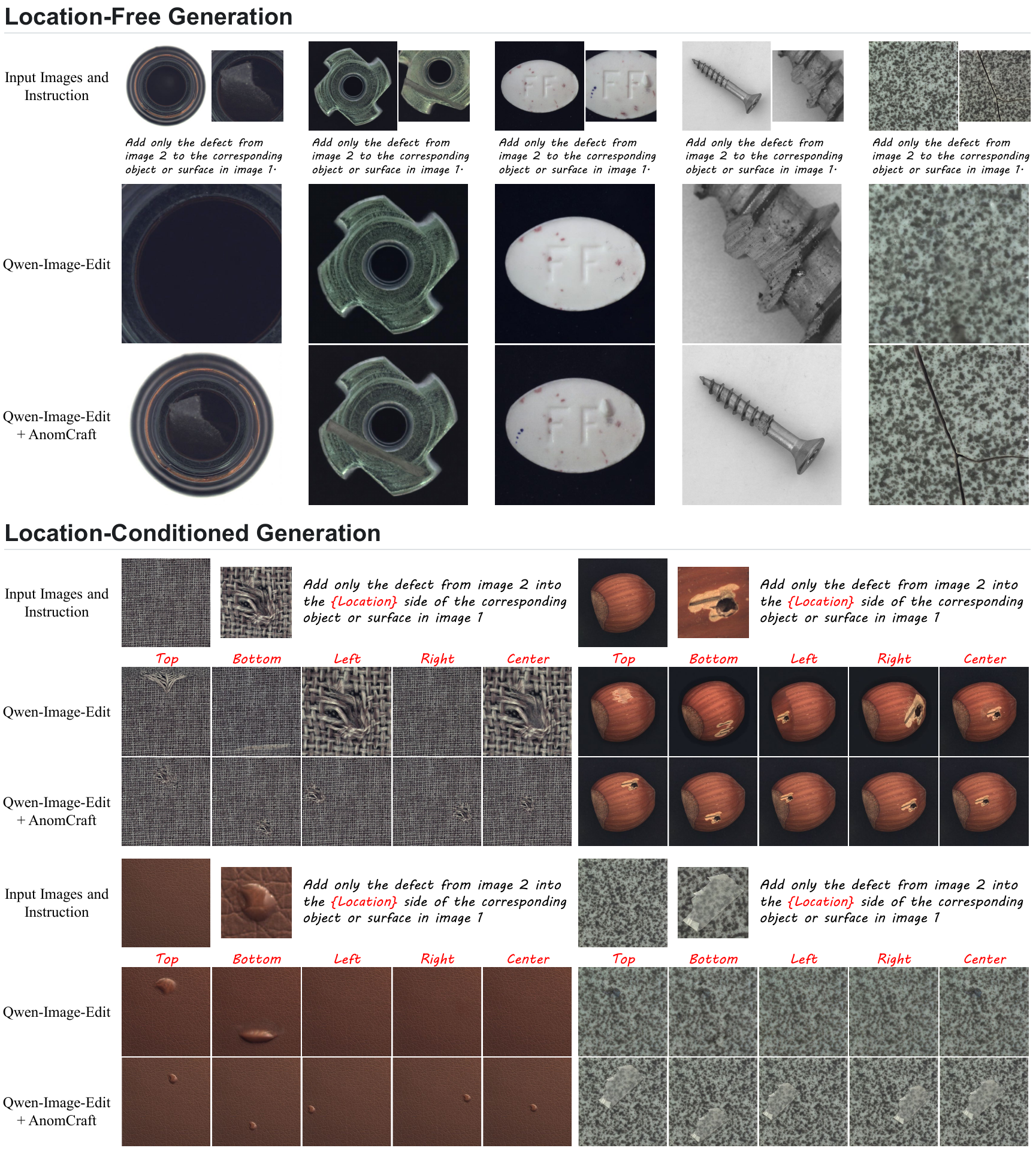}}
    \caption{Additional qualitative results for Qwen-Image-Edit before and after AnomCraft adaptation. The upper panel shows location-free generation, while the lower panel presents location-conditioned generation under five spatial instructions. Each example includes the normal input, anomaly reference, and corresponding generation results.
    }
    \label{fig:vis_qwen}
\end{figure*}

\begin{figure*}[t]
\centering{\includegraphics[width=\linewidth]{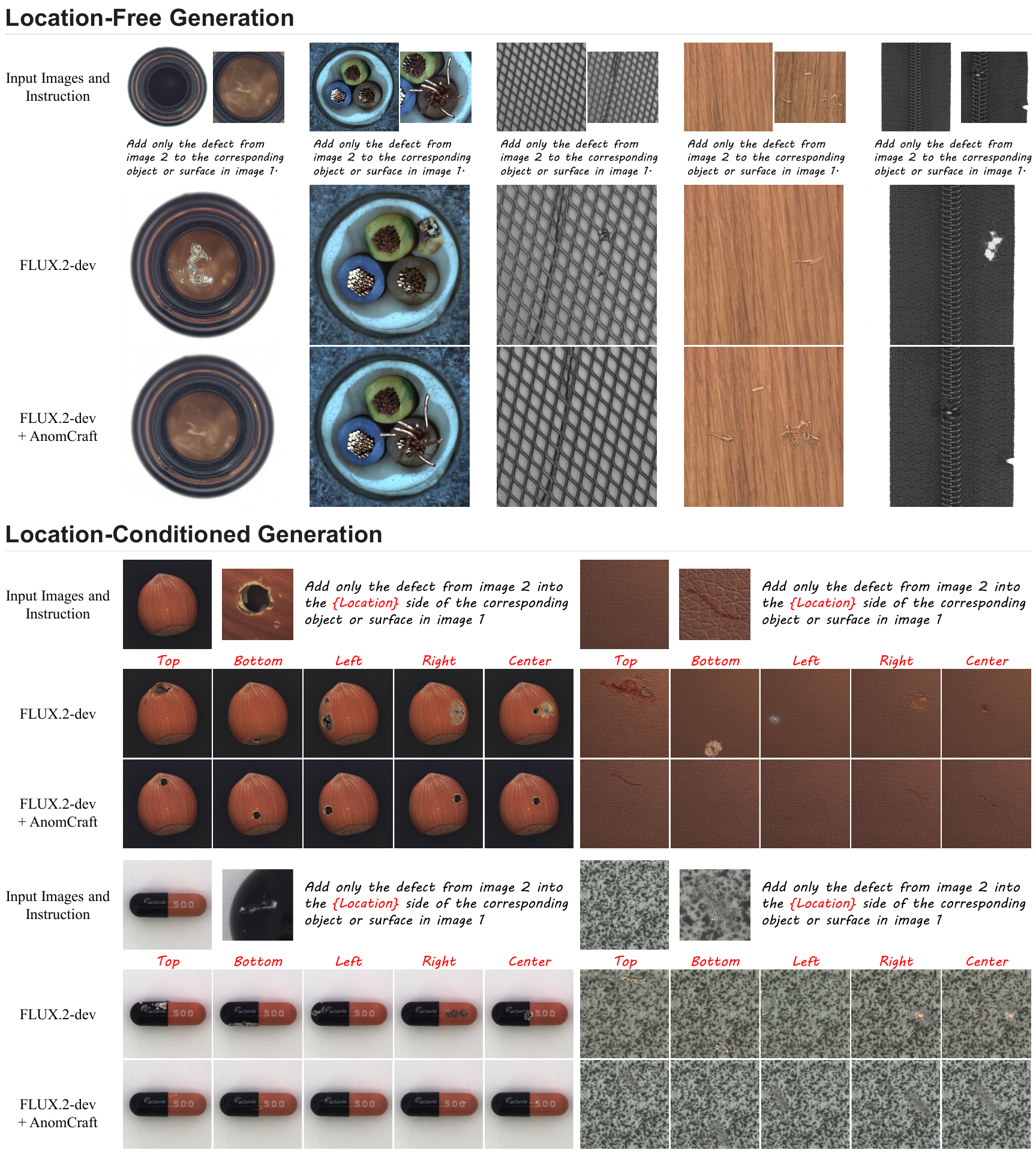}}
    \caption{Additional qualitative results for FLUX.2-dev before and after AnomCraft adaptation. The upper panel shows location-free generation, while the lower panel presents location-conditioned generation under five spatial instructions. Each example includes the normal input, anomaly reference, and corresponding generation results.
    }
    \label{fig:vis_flux2_dev}
\end{figure*}

Fig.~\ref{fig:vis_flux2_4b}, Fig.~\ref{fig:vis_flux2_9b}, Fig.~\ref{fig:vis_flux1_kontext}, Fig.~\ref{fig:vis_qwen}, and Fig.~\ref{fig:vis_flux2_dev} present additional qualitative comparisons between five pretrained image editing backbones and their AnomCraft-adapted counterparts across diverse product categories and anomaly types.
The results cover both location-free and location-conditioned generation under five spatial instructions.
As shown, pretrained models often struggle to faithfully transfer reference-specific anomaly appearances, follow spatial instructions, or preserve unaffected normal content.
In contrast, AnomCraft-adapted models demonstrate improved reference consistency, spatial alignment, and background preservation across different scenarios.
Notably, the results include both visually prominent defects and subtle, low-contrast anomalies, such as fine scratches and minor texture variations.
These examples further illustrate the ability of AnomCraft to transfer fine-grained anomaly characteristics from reference images while accommodating diverse defect appearances and spatial locations.

%% file: main.bib
@String(CVPR= {IEEE Conf. Comput. Vis. Pattern Recog.})

@String(ICCV= {Int. Conf. Comput. Vis.})

@String(ECCV= {Eur. Conf. Comput. Vis.})

@String(ICLR = {Int. Conf. Learn. Represent.})

@String(AAAI = {AAAI})

@String(CVPR  = {CVPR})

@String(ICCV  = {ICCV})

@String(ECCV  = {ECCV})

@String(ICLR  = {ICLR})

@inproceedings{DFMGAN,
  title={Few-shot defect image generation via defect-aware feature manipulation},
  author={Duan, Yuxuan and Hong, Yan and Niu, Li and Zhang, Liqing},
  booktitle={Proceedings of the AAAI conference on artificial intelligence},
  volume={37},
  number={1},
  pages={571--578},
  year={2023}
}

@inproceedings{AnomalyDiffusion,
  title={Anomalydiffusion: Few-shot anomaly image generation with diffusion model},
  author={Hu, Teng and Zhang, Jiangning and Yi, Ran and Du, Yuzhen and Chen, Xu and Liu, Liang and Wang, Yabiao and Wang, Chengjie},
  booktitle={Proceedings of the AAAI conference on artificial intelligence},
  volume={38},
  number={8},
  pages={8526--8534},
  year={2024}
}

@inproceedings{DualAnoDiff,
  title={Dual-interrelated diffusion model for few-shot anomaly image generation},
  author={Jin, Ying and Peng, Jinlong and He, Qingdong and Hu, Teng and Wu, Jiafu and Chen, Hao and Wang, Haoxuan and Zhu, Wenbing and Chi, Mingmin and Liu, Jun and others},
  booktitle={2025 IEEE/CVF Conference on Computer Vision and Pattern Recognition (CVPR)},
  pages={30420--30429},
  year={2025},
  organization={IEEE}
}

@inproceedings{SeaS,
  title={Seas: few-shot industrial anomaly image generation with separation and sharing fine-tuning},
  author={Dai, Zhewei and Zeng, Shilei and Liu, Haotian and Li, Xurui and Xue, Feng and Zhou, Yu},
  booktitle={2025 IEEE/CVF International Conference on Computer Vision (ICCV)},
  pages={23135--23144},
  year={2025},
  organization={IEEE}
}

@inproceedings{AnomalyAny,
  title={Unseen visual anomaly generation},
  author={Sun, Han and Cao, Yunkang and Dong, Hao and Fink, Olga},
  booktitle={2025 IEEE/CVF Conference on Computer Vision and Pattern Recognition (CVPR)},
  pages={25508--25517},
  year={2025},
  organization={IEEE}
}

@inproceedings{DeltaDeno,
  title={Deltadeno: Zero-shot anomaly generation via delta-denoising attribution},
  author={Xu, Chaoran and Lv, Chengkan and Chen, Qiyu and Cao, Yunkang and Zhang, Feng and Zhang, Zhengtao},
  booktitle={European Conference on Computer Vision},
  pages={236--253},
  year={2026},
  organization={Springer}
}

@inproceedings{TF-IDG,
  title={Training-free industrial defect generation with diffusion models},
  author={Xu, Ruyi and Chiu, Yen-Tzu and Chen, Tai-I and Chew, Oscar and Chuang, Yung-Yu and Cheng, Wen-Huang},
  booktitle={2025 IEEE/CVF International Conference on Computer Vision (ICCV)},
  pages={24214--24223},
  year={2025},
  organization={IEEE}
}

@inproceedings{O2MAG,
  title={One-to-More: High-fidelity training-free anomaly generation with attention control},
  author={Rao, Haoxiang and Wang, Zhao and Si, Chenyang and Lyu, Yan and Duan, Yuanyi and Zhao, Fang and Shan, Caifeng},
  booktitle={Proceedings of the IEEE/CVF Conference on Computer Vision and Pattern Recognition},
  pages={28492--28501},
  year={2026}
}

@article{UniDG,
  title={Large-Scale Universal Defect Generation: Foundation Models and Datasets},
  author={Fan, Yuanting and Liu, Jun and Gao, Bin-Bin and Chen, Xiaochen and Lin, Yuhuan and Dai, Zhewei and Zhan, Jiawei and Wang, Chengjie},
  journal={arXiv preprint arXiv:2604.08915},
  year={2026}
}

@article{Flux.1_kontext,
  title={Flux. 1 kontext: Flow matching for in-context image generation and editing in latent space},
  author={Labs, Black Forest and Batifol, Stephen and Blattmann, Andreas and Boesel, Frederic and Consul, Saksham and Diagne, Cyril and Dockhorn, Tim and English, Jack and English, Zion and Esser, Patrick and others},
  journal={arXiv preprint arXiv:2506.15742},
  year={2025}
}

@article{Qwen-image,
  title={Qwen-image technical report},
  author={Wu, Chenfei and Li, Jiahao and Zhou, Jingren and Lin, Junyang and Gao, Kaiyuan and Yan, Kun and Yin, Sheng-ming and Bai, Shuai and Xu, Xiao and Chen, Yilei and others},
  journal={arXiv preprint arXiv:2508.02324},
  year={2025}
}

@misc{FLUX.2,
    author={Black Forest Labs},
    title={{FLUX.2: Frontier Visual Intelligence}},
    year={2025},
    howpublished={\url{https://bfl.ai/blog/flux-2}},
}

@misc{flux2024,
    author={Black Forest Labs},
    title={FLUX},
    year={2024},
    note={Model variant: FLUX.1-Fill-dev},
    howpublished={\url{https://github.com/black-forest-labs/flux}}
}

@inproceedings{MVTec,
  title={MVTec AD—A comprehensive real-world dataset for unsupervised anomaly detection},
  author={Bergmann, Paul and Fauser, Michael and Sattlegger, David and Steger, Carsten},
  booktitle={2019 IEEE/CVF Conference on Computer Vision and Pattern Recognition (CVPR)},
  pages={9584--9592},
  year={2019},
  organization={IEEE}
}

@inproceedings{location-cvpr,
  title={Graph cut with ordering constraints on labels and its applications},
  author={Liu, Xiaoqing and Veksler, Olga and Samarabandu, Jagath},
  booktitle={2008 IEEE Conference on Computer Vision and Pattern Recognition},
  pages={1--8},
  year={2008},
  organization={IEEE}
}

@article{location-pami,
  title={Order-preserving moves for graph-cut-based optimization},
  author={Liu, Xiaoqing and Veksler, Olga and Samarabandu, Jagath},
  journal={IEEE transactions on pattern analysis and machine intelligence},
  volume={32},
  number={7},
  pages={1182--1196},
  year={2009},
  publisher={IEEE}
}

@inproceedings{sam3,
  title={Sam 3: Segment anything with concepts},
  author={Carion, Nicolas and Gustafson, Laura and Hu, Yuan-Ting and Debnath, Shoubhik and Hu, Ronghang and Suris Coll-Vinent, Didac and Ryali, Chaitanya and Alwala, Kalyan Vasudev and Khedr, Haitham and Huang, Andrew and others},
  booktitle={International conference on learning representations},
  volume={2026},
  pages={138846--138923},
  year={2026}
}

@article{GEdit-Bench,
  title={Step1x-edit: A practical framework for general image editing},
  author={Liu, Shiyu and Han, Yucheng and Xing, Peng and Yin, Fukun and Wang, Rui and Cheng, Wei and Liao, Jiaqi and Wang, Yingming and Fu, Honghao and Han, Chunrui and others},
  journal={arXiv preprint arXiv:2504.17761},
  year={2025}
}

@inproceedings{AnyEdit-Test,
  title={Anyedit: Mastering unified high-quality image editing for any idea},
  author={Yu, Qifan and Chow, Wei and Yue, Zhongqi and Pan, Kaihang and Wu, Yang and Wan, Xiaoyang and Li, Juncheng and Tang, Siliang and Zhang, Hanwang and Zhuang, Yueting},
  booktitle={2025 IEEE/CVF Conference on Computer Vision and Pattern Recognition (CVPR)},
  pages={26125--26135},
  year={2025},
  organization={IEEE}
}

@article{PIE-Bench,
  title={PnP Inversion: Boosting Diffusion-based Editing with 3 Lines of Code},
  author={Ju, Xuan and Zeng, Ailing and Bian, Yuxuan and Liu, Shaoteng and Xu, Qiang},
  journal={International Conference on Learning Representations ({ICLR})},
  year={2024}
}

@inproceedings{Ice-bench,
  title={Ice-bench: A unified and comprehensive benchmark for image creating and editing},
  author={Pan, Yulin and He, Xiangteng and Mao, Chaojie and Han, Zhen and Jiang, Zeyinzi and Zhang, Jingfeng and Liu, Yu},
  booktitle={2025 IEEE/CVF International Conference on Computer Vision (ICCV)},
  pages={16586--16596},
  year={2025},
  organization={IEEE}
}

@article{Dinov2,
  title={Dinov2: Learning robust visual features without supervision},
  author={Oquab, Maxime and Darcet, Timoth{\'e}e and Moutakanni, Th{\'e}o and Vo, Huy and Szafraniec, Marc and Khalidov, Vasil and Fernandez, Pierre and Haziza, Daniel and Massa, Francisco and El-Nouby, Alaaeldin and others},
  journal={arXiv preprint arXiv:2304.07193},
  year={2023}
}

@inproceedings{clip,
  title={Learning transferable visual models from natural language supervision},
  author={Radford, Alec and Kim, Jong Wook and Hallacy, Chris and Ramesh, Aditya and Goh, Gabriel and Agarwal, Sandhini and Sastry, Girish and Askell, Amanda and Mishkin, Pamela and Clark, Jack and others},
  booktitle={International conference on machine learning},
  pages={8748--8763},
  year={2021},
  organization={PmLR}
}

@inproceedings{Lime,
  title={Lime: Localized image editing via attention regularization in diffusion models},
  author={Simsar, Enis and Tonioni, Alessio and Xian, Yongqin and Hofmann, Thomas and Tombari, Federico},
  booktitle={2025 IEEE/CVF Winter Conference on Applications of Computer Vision (WACV)},
  pages={222--231},
  year={2025},
  organization={IEEE}
}

@inproceedings{ReAtCo,
  title={Re-attentional controllable video diffusion editing},
  author={Wang, Yuanzhi and Li, Yong and Liu, Mengyi and Zhang, Xiaoya and Liu, Xin and Cui, Zhen and Chan, Antoni B},
  booktitle={Proceedings of the AAAI Conference on Artificial Intelligence},
  volume={39},
  number={8},
  pages={8123--8131},
  year={2025}
}

@inproceedings{lpips,
  title={The unreasonable effectiveness of deep features as a perceptual metric},
  author={Zhang, Richard and Isola, Phillip and Efros, Alexei A and Shechtman, Eli and Wang, Oliver},
  booktitle={2018 IEEE/CVF conference on computer vision and pattern recognition},
  pages={586--595},
  year={2018},
  organization={IEEE}
}

@inproceedings{CutPaste,
  title={Cutpaste: Self-supervised learning for anomaly detection and localization},
  author={Li, Chun-Liang and Sohn, Kihyuk and Yoon, Jinsung and Pfister, Tomas},
  booktitle={2021 IEEE/CVF conference on computer vision and pattern recognition (CVPR)},
  pages={9659--9669},
  year={2021},
  organization={IEEE}
}

@inproceedings{DRAEM,
  title={DR{\AE}M--A discriminatively trained reconstruction embedding for surface anomaly detection},
  author={Zavrtanik, Vitjan and Kristan, Matej and Sko{\v{c}}aj, Danijel},
  booktitle={2021 IEEE/CVF International Conference on Computer Vision (ICCV)},
  pages={8310--8319},
  year={2021},
  organization={IEEE}
}

@inproceedings{Defect-GAN,
  title={Defect-GAN: High-fidelity defect synthesis for automated defect inspection},
  author={Zhang, Gongjie and Cui, Kaiwen and Hung, Tzu-Yi and Lu, Shijian},
  booktitle={2021 IEEE winter conference on applications of computer vision (WACV)},
  pages={2523--2533},
  year={2021},
  organization={IEEE}
}

@inproceedings{DefectFill,
  title={Defectfill: Realistic defect generation with inpainting diffusion model for visual inspection},
  author={Song, Jaewoo and Park, Daemin and Baek, Kanghyun and Lee, Sangyub and Choi, Jooyoung and Kim, Eunji and Yoon, Sungroh},
  booktitle={2025 IEEE/CVF Conference on Computer Vision and Pattern Recognition (CVPR)},
  pages={18718--18727},
  year={2025},
  organization={IEEE}
}

@InProceedings{APO,
  title={Anomaly-Preference Image Generation},
  author={Wang, Fuyun and Wang, Yuanzhi and Guo, Xu and Huang, Sujia and Zhang, Tong and Wang, Dan and Liu, Xin and Yan, Hui and Cui, Zhen},
  booktitle={Proceedings of the 43rd International Conference on Machine Learning},
  pages={130395--130409},
  year={2026},
  volume={306}
}

@inproceedings{CHIMERA,
  title={CHIMERA: Controllable High-quality Image-Mask Extraction for Reliable Diffusion-Based Anomaly Synthesis},
  author={Lee, JoungBin and Lee, Hyunkoo and Yang, Jini and Kim, Chaehyun and Yi, Jung and Hwangbo, Seok and Lee, Hyeoncheol and Chun, Minho and Jeong, Eunjo and Kim, Seungryong},
  booktitle={Proceedings of the AAAI Conference on Artificial Intelligence},
  volume={40},
  number={7},
  pages={5890--5898},
  year={2026}
}

@inproceedings{Anomagic,
  title={Anomagic: Crossmodal prompt-driven zero-shot anomaly generation},
  author={Jiang, Yuxin and Luo, Wei and Zhang, Hui and Chen, Qiyu and Yao, Haiming and Shen, Weiming and Cao, Yunkang},
  booktitle={Proceedings of the AAAI Conference on Artificial Intelligence},
  volume={40},
  number={7},
  pages={5485--5493},
  year={2026}
}

@inproceedings{InstructPix2Pix,
  title={Instructpix2pix: Learning to follow image editing instructions},
  author={Brooks, Tim and Holynski, Aleksander and Efros, Alexei A},
  booktitle={2023 IEEE/CVF Conference on Computer Vision and Pattern Recognition (CVPR)},
  pages={18392--18402},
  year={2023},
  organization={IEEE}
}

@article{MagicBrush,
  title={Magicbrush: A manually annotated dataset for instruction-guided image editing},
  author={Zhang, Kai and Mo, Lingbo and Chen, Wenhu and Sun, Huan and Su, Yu},
  journal={Advances in neural information processing systems},
  volume={36},
  pages={31428--31449},
  year={2023}
}

@InProceedings{visa,
author={Zou, Yang and Jeong, Jongheon
and Pemula, Latha and Zhang, Dongqing
and Dabeer, Onkar},
title={SPot-the-Difference Self-supervised Pre-training for Anomaly Detection and Segmentation},
booktitle={Computer Vision -- ECCV 2022},
year={2022},
pages={392--408}
}

@article{REDiff-AD,
  title={REDiff-AD: No Training and No Target Masks for Industrial Anomaly Image Generation via Diversity-Driven In-Context MMDiT},
  author={Tsai, Chih-Yu and Chang, Chih-Heng and Ding, Jian-Jiun},
  journal={arXiv preprint arXiv:2611.10875},
  year={2026}
}
